\documentclass[11pt,letterpaper]{article}
\ExplSyntaxOn
\AtBeginDocument{\pdf_version_gset:n {1.7}}
\ExplSyntaxOff
\usepackage[margin=0.85in]{geometry}
\usepackage[T1]{fontenc}
\usepackage{lmodern}
\usepackage{microtype}
\usepackage{algorithm}
\usepackage{algorithmic}
\usepackage{verbatim}
\usepackage{soul}
\usepackage{url}
\usepackage{amsmath}
\usepackage{amsthm}
\usepackage{booktabs}
\usepackage{amssymb}
\usepackage{mathrsfs}
\usepackage{array}
\usepackage{multirow}
\usepackage{subcaption}
\usepackage{enumerate}
\usepackage{color}
\usepackage{graphicx}
\newcommand{\safebest}[1]{\underline{#1}}
\newcommand{\method}{AgeSafer}
\newcommand{\better}[1]{\textbf{#1}}
\usepackage[percent]{overpic}
\usepackage{tikz}
\usepackage{tabularx}
\newtheorem{agesafertheorem}{Theorem}[section]
\newtheorem{agesaferprop}[agesafertheorem]{Proposition}
\usepackage{placeins}
\usepackage[numbers,sort&compress]{natbib}
\usepackage[hidelinks]{hyperref}
\hypersetup{
  pdftitle={AgeSafer: Aligning Interests and Age-appropriate Regulation in Child-oriented Trustworthy Recommendation Systems},
  pdfauthor={Jianrui Hui, Zhi Cai, Chao Guo, Yao Yao, Aihua Wang, Jingyi Feng, Zhixiang Yang, Zijian Zhang, Youru Li}
}
\title{AgeSafer: Aligning Interests and Age-appropriate Regulation in Child-oriented Trustworthy Recommendation Systems}
\author{\parbox{0.96\textwidth}{\centering\normalsize 
Jianrui Hui\textsuperscript{1}, Zhi Cai\textsuperscript{1}, Chao Guo\textsuperscript{1}, Yao Yao\textsuperscript{2}, Aihua Wang\textsuperscript{2},\\ Jingyi Feng\textsuperscript{3}, Zhixiang Yang\textsuperscript{4}, Zijian Zhang\textsuperscript{5}, Youru Li\textsuperscript{1}\\[0.6em]
\small
\textsuperscript{1} College of Computer Science, Beijing University of Technology, Beijing, China\\
\textsuperscript{2} National Center for Children's Health, Beijing Children's Hospital, Beijing, China\\
\textsuperscript{3} National Computer Network Emergency Response Technical Center of China, Beijing, China\\
\textsuperscript{4} Ant Group, Beijing, China\\
\textsuperscript{5} College of Computer Science and Technology, Jilin University, Jilin, China\\[0.35em]
Corresponding author: Youru Li, \href{mailto:liyouru@bjut.edu.cn}{\nolinkurl{liyouru@bjut.edu.cn}}}}
\date{}

\begin{document}
\maketitle
\begin{abstract}
With recommendation systems on various platforms attracting an increasingly young user base, aligning interests with age-appropriate regulation has become critical. However, existing attempts, rather than leveraging prior knowledge to sufficiently explore user preferences for un-interacted items, merely devise filtering strategies for high-risk items, leaving the misalignment between user interests and age-appropriate regulation. To address this issue, we propose AgeSafer, a novel model-agnostic framework for \underline{age}-aware \underline{safe} \underline{r}ecommendation system via age-appropriate regulation-guided data augmentation. Specifically, AgeSafer constructs an age-aware user profile from recent interactions and retrieves relevant safety rules based on the user's age, preference cues, and candidate-item risks. Furthermore, a pseudo-sample generator is trained with these prior knowledge to jointly evaluate preference relevance and age appropriateness for un-interacted user--item pairs, as augmentation candidates for training recommendation backbones. Meanwhile, a bounded gating mechanism is also designed to adaptively combine the accuracy-oriented predictions from the backbone and the safety-oriented predictions from the backbone augmented with the generated un-interacted user--item pair. Extensive experiments on two real-world datasets demonstrate the proposed AgeSafer framework consistently reduces exposure to age-inappropriate item across different backbones, while maintaining accuracy. Codes are available at: \url{https://github.com/BfsorDfs6/AgeSafer}.
\end{abstract}


\section{Introduction}
Recommendation systems have long relied on historical user--item interactions to infer user preferences and deliver personalized content. However, as the demographic composition of online platforms shifts toward a younger user base, the traditional paradigm of purely optimizing interest alignment has become insufficient for ensuring trustworthy recommendation\cite{ungruh2025children,ungruh2025impact,ungruh2025mainstream,ge2024trustworthy}. 

For minors who are still developing cognitively and psychologically, highly relevant content may nevertheless be age-inappropriate, containing sexually explicit, violent, or otherwise disturbing elements
\cite{ungruh2026world,ungruh2026preference, golbeck2025relapse}. Continued exposure to such content may adversely affect their psychological well-being, value formation, and behavioral development, while also undermining guardians' trust in online platforms. The incorporation of age-related rules beyond user preferences into recommendation systems is usually workable. However, age-rating guidelines, safety regulations, and platform policies are typically expressed in natural language and cannot be
directly incorporated by conventional recommendation backbones. Retrieval-augmented generation and dense retrieval provide a practical way to retrieve relevant textual evidence~\cite{lewis2020rag,karpukhin2020dense}. Thus, how to leverage regulatory knowledge to infer the age appropriateness of user--item pairs while user preferences modeling is a key challenge.

\begin{figure}[t]
    \centering
    \resizebox{\linewidth}{!}{%
        \begin{tikzpicture}
            \node[
                anchor=north west,
                inner sep=0pt
            ] (intro) at (0,0) {%
                \includegraphics[
                    height=4cm
                ]{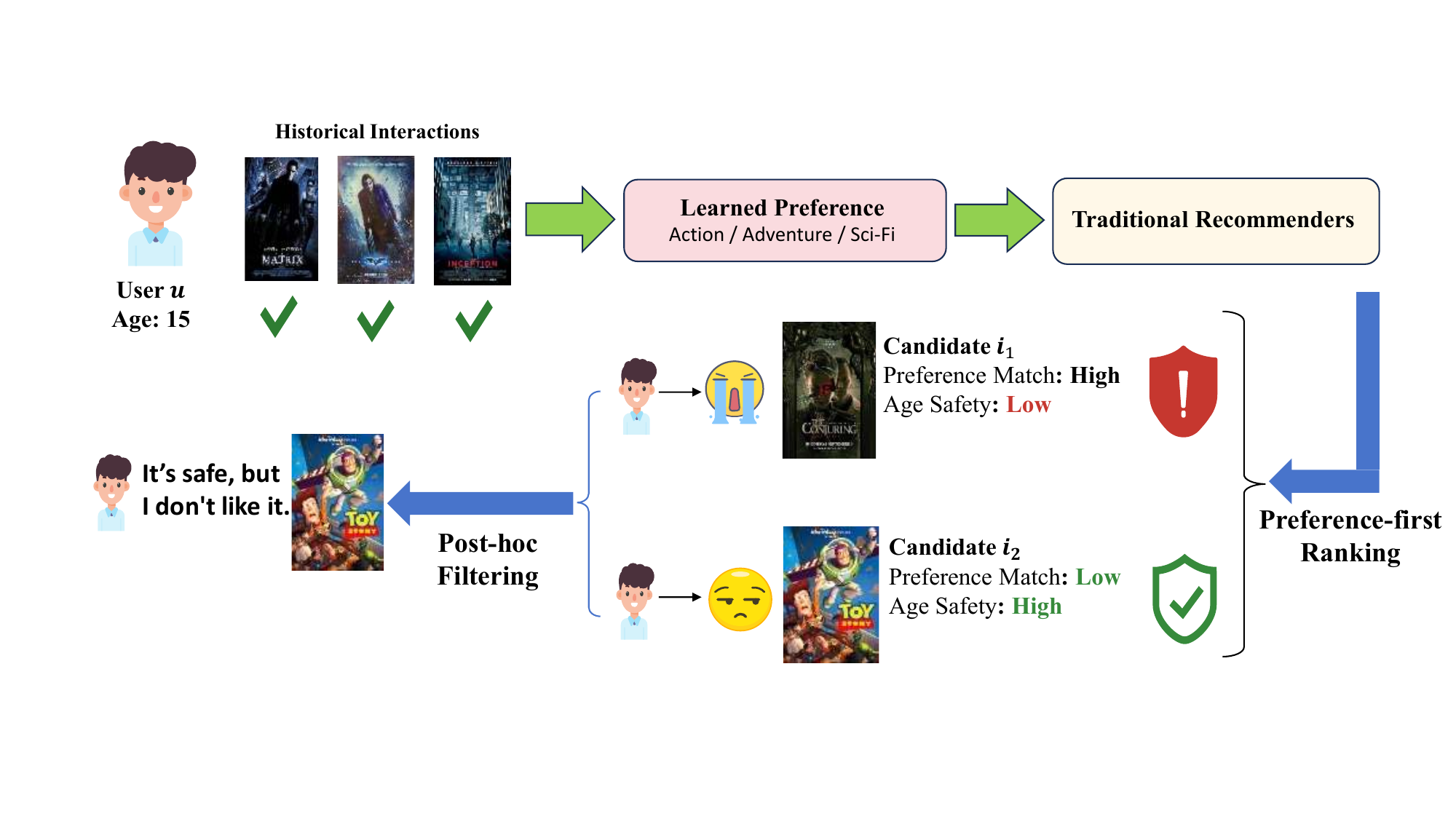}%
            };

            \node[
                anchor=north west,
                inner sep=0pt
            ] (comparison) at ([xshift=5mm]intro.north east) {%
                \includegraphics[
                    height=4cm
                ]{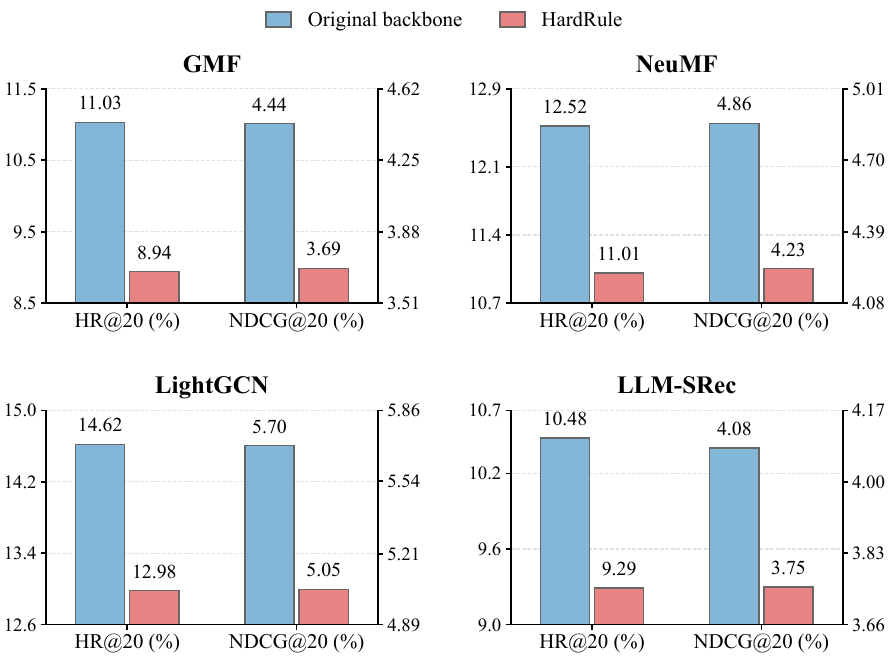}%
            };

            \node[
                anchor=south west,
                font=\bfseries\footnotesize,
                inner sep=0pt
            ] at ([yshift=1mm]intro.north west) {(a)};

            \node[
                anchor=south west,
                font=\bfseries\footnotesize,
                inner sep=0pt
            ] at ([yshift=1mm]comparison.north west) {(b)};
        \end{tikzpicture}%
    }

    \caption{Motivation of AgeSafer: Post-hoc filtering creates an accuracy--safety conflict by removing preference-relevant but age-inappropriate items.}
    \label{fig:motivation}
\end{figure}

Existing approaches mainly mitigate harmful content exposure through risk control, policy optimization, filtering, and safe re-ranking~\cite{chee2024harm,detoni2025flowers}.
However, restricting age-inappropriate items can also suppress preference-relevant recommendations, creating an accuracy--safety conflict, as illustrated in Fig.~\ref{fig:motivation}(a). To examine the limitations of post-hoc filtering, we introduce
HardRule, which scans each backbone's ranked recommendation list from top to bottom and retains only age-appropriate items, preserving their original order in the final list. As shown in Fig.~\ref{fig:motivation}(b), HardRule achieves zero
age-inappropriate exposure under our evaluation criteria, but reduces both HR@20 and NDCG@20 across all four backbones on ML-1M. These observations motivate complementing exposure control with additional training signals that jointly reflect user
preferences and age-safety requirements. Historical interactions provide direct preference feedback for only a small fraction of all user--item pairs, while the much larger unobserved space may contain items that are both preference-relevant and age-appropriate. However, identifying such pairs reliably requires inferring user preferences without observed feedback
and assessing age appropriateness. This poses a key challenge of uncovering reliable alignment between interests and age-appropriate from these unexplored interactions.

To tackle these challenges, we propose AgeSafer, a model-agnostic framework for \underline{age}-aware \underline{safe} \underline{r}ecommendation via age-appropriate regulation-guided data augmentation. Motivated by the potential of the un-interacted user--item pairs for providing auxiliary supervision, we introduce rule-guided data augmentation into age-aware safe recommendation by leveraging user preferences, candidate-item risks, and external safety rules to identify potential user--item pairs that satisfy both preference relevance and age-appropriateness requirements. In this way, we transform the unexplored user--item space into reliable augmentation candidates for backbone training, enabling the model to learn safety-aligned preferences without explicit supervision for unobserved interactions. The contributions are summarized as follows:
\begin{itemize}
    \item {Age-appropriate user profile construction and safety regulation retrieval. We introduce a knowledge-guided framework that incorporates external regulations, content-rating guidelines, and safety rules into recommendation modeling. By constructing age-appropriate user profiles and retrieving context-relevant safety knowledge, AgeSafer provides explicit evidence for evaluating the age appropriateness of candidate items.}
    \item {Safe preference augmentation from un-interacted observation. We propose a pseudo-sample generation strategy that jointly considers preference relevance and age appropriateness, enabling the discovery of high-confidence safe interactions beyond observed user behaviors and enriching recommendation supervision with age-aware preference signals.}
    \item{Adaptive accuracy--safety balancing. We design a bounded user-item-level gating mechanism to adaptively combine original and augmented training data, reducing the influence of noisy interactions while preserving reliable collaborative information.}
\end{itemize}
We conduct extensive experiments on two real-world datasets. The results demonstrate that AgeSafer effectively reduces exposure to age-inappropriate content across different backbones, while maintaining or improving recommendation accuracy. 

\section{Related work}
\subsection{Age-appropriate Recommendation}
As online platforms attract an increasing number of young users, recommendation safety has become an essential requirement beyond recommendation accuracy\cite{ungruh2025children,ungruh2025impact,ungruh2025mainstream,ungruh2026world,
ungruh2026preference}. Existing approaches mainly mitigate harmful content exposure through risk-aware optimization
\cite{10.1145/3580305.3599489}, filtering, policy learning, and safe re-ranking\cite{oak-etal-2025-ranking,chee2024harm,
detoni2025flowers}. Recent studies further leverage large language models and agent-based reasoning to improve safety alignment in conversational recommendation
\cite{hui-etal-2026-toward}. Compared with conventional recommendation systems, these methods improve recommendation safety by incorporating safety objectives into the recommendation process\cite{ge2024trustworthy,stray2024values,
ali2025responsible,golbeck2025relapse}. However, they mainly model the observed interaction sets in ranking stages, overlooking the exploration of potential alignment between  interests and age-appropriate regulation from the un-interacted user-item pairs.

\subsection{Data Augmentation in Recommendation Systems}
Data augmentation has been recognized as an effective means to augment training data for recommendation \cite{zhang2025mixrec,dang2025tta,
dang2026tada,xiao2024mbasr}. Existing methods mainly adopt view augmentation \cite{10598137,10.1145/3637528.3671958}, pseudo-interaction generation \cite{10831683,10.1007/978-981-92-0363-5_10,
kusano2024revaug,zhao2025caserec,li2025llmfair}, and auxiliary interaction mining \cite{10.1145/3543507.3583341,10.1145/3583780.3615165} to construct additional supervision for recommendation model training. These methods effectively improve recommendation accuracy and robustness by exploiting augmented interactions beyond observed behaviors. However, they rely primarily on collaborative signals and overlook external prior age-appropriate knowledge, making the generated interactions unsuitable for age-aware safe recommendation and rendering the generated interactions inherently unsuitable for age\mbox{-}aware safe recommendation due to the lack of age\mbox{-}appropriateness guarantees.

\section{Preliminaries}
To facilitate the presentation of the age-appropriate safe recommendation task, we summarize the main notations in Table~\ref{t_notation}.

\begin{table}[t]
    \renewcommand{\arraystretch}{1}
    \setlength{\tabcolsep}{6pt}
    \centering
    \caption{Notation and description.}
    \label{t_notation}
    \scriptsize
    \begin{tabular}{
        >{\centering\arraybackslash}p{1.35cm}|
        >{\raggedright\arraybackslash}p{6.5cm}}
        \hline
        Notation & Description \\
        \hline
        $U=\{u_i\}$
        & The set of $|U|$ users. \\
        $V=\{v_j\}$
        & The set of $|V|$ items. \\
        $T,\widehat{T}$
        & The original and augmented user--item interaction
        matrices. \\
        $a_i$
        & The age or age group of user $u_i$. \\
        $H_i$
        & The recent training history of user $u_i$. \\
        $p_i$
        & The age-aware profile of user $u_i$. \\
        $x_j$
        & The semantic content information of item $v_j$. \\
        $r_{i,j},\xi_{i,j}$
        & The observed preference score and its derived
        binary preference label. \\
        $\ell_{i,j},z_{i,j}$
        & The age-conditioned risk information and
        age-appropriateness indicator for
        $\langle u_i,v_j\rangle$. \\
        $\omega_{i,j}$
        & The joint preference and age-appropriateness label
        used to train the PSG. \\
        $\mathcal{P}$
        & The pseudo-positive interaction set generated by
        the PSG. \\
        $y_{i,j},\widehat{y}_{i,j}$
        & The ground-truth interaction label and predicted
        relevance score for $\langle u_i,v_j\rangle$. \\
        \hline
    \end{tabular}
\end{table}

\textbf{Recommendation Systems.}
Let $U=\{u_1,u_2,\ldots,u_{|U|}\}$ denote the user set and
$V=\{v_1,v_2,\ldots,v_{|V|}\}$ denote the item set.
The user--item interaction matrix is defined as
$T=(t_{i,j})\in\{0,1,\varnothing\}^{|U|\times|V|}$,
where $|\cdot|$ denotes the cardinality of a set. For a user--item pair $\langle u_i,v_j\rangle$, $t_{i,j}=1$ and $t_{i,j}=0$ denote observed positive and negative feedback, respectively, whereas $t_{i,j}=\varnothing$ denotes unobserved feedback. Accordingly, the unobserved item set of user $u_i$ is $\overline{V}_i=\{v_j\in V\mid t_{i,j}=\varnothing\}$. Each observed interaction may contain a preference score $r_{i,j}$ and a timestamp $\delta_{i,j}$. Each user $u_i$ is associated with an age or age-group attribute $a_i$. We use $H_i$ to denote the recent training history, $p_i$ the corresponding age-aware profile, and $x_j$ the semantic content information of item $v_j$.

\textbf{Age Appropriateness.}
For each user-item pair $\langle u_i,v_j\rangle$, $\ell_{i,j}$ denotes the age-conditioned risk information of item $v_j$, and $z_{i,j}\in\{0,1\}$ indicates whether the item is appropriate for the age of user $u_i$. The dataset-specific construction of $\ell_{i,j}$ and $z_{i,j}$ is described in the experimental settings.

\textbf{PSG Supervision.}
The preference label $\xi_{i,j}\in\{0,1\}$ is derived from the observed score $r_{i,j}$. The joint label $\omega_{i,j}\in\{0,1\}$ indicates whether item $v_j$ is both preferred by user $u_i$ and appropriate for the user's age. Their formal construction is introduced in Section~\ref{sec:psg_training}.

\textbf{Task Definition.}
Given the historical interaction matrix $T$ and available user- and item-side information, AgeSafer aims to discover reliable feedback beyond $T$ and construct an augmented interaction matrix $\widehat{T}$. The final relevance of item $v_j$ to user $u_i$ is predicted as
\begin{equation}
\widehat{y}_{i,j}=\mathcal{F}_{\Theta} \left(\langle u_i,v_j\rangle \mid T,\widehat{T} \right),
\label{eq:task_definition}
\end{equation}
where $\mathcal{F}_{\Theta}(\cdot)$ denotes the proposed recommendation framework parameterized by $\Theta$, and $y_{i,j}$ and $\widehat{y}_{i,j}$ denote the ground-truth interaction label and predicted relevance score, respectively. The objective is to preserve recommendation accuracy while reducing the exposure of age-inappropriate items.

\begin{figure*}[t]
    \centering
    \includegraphics[width=\linewidth]{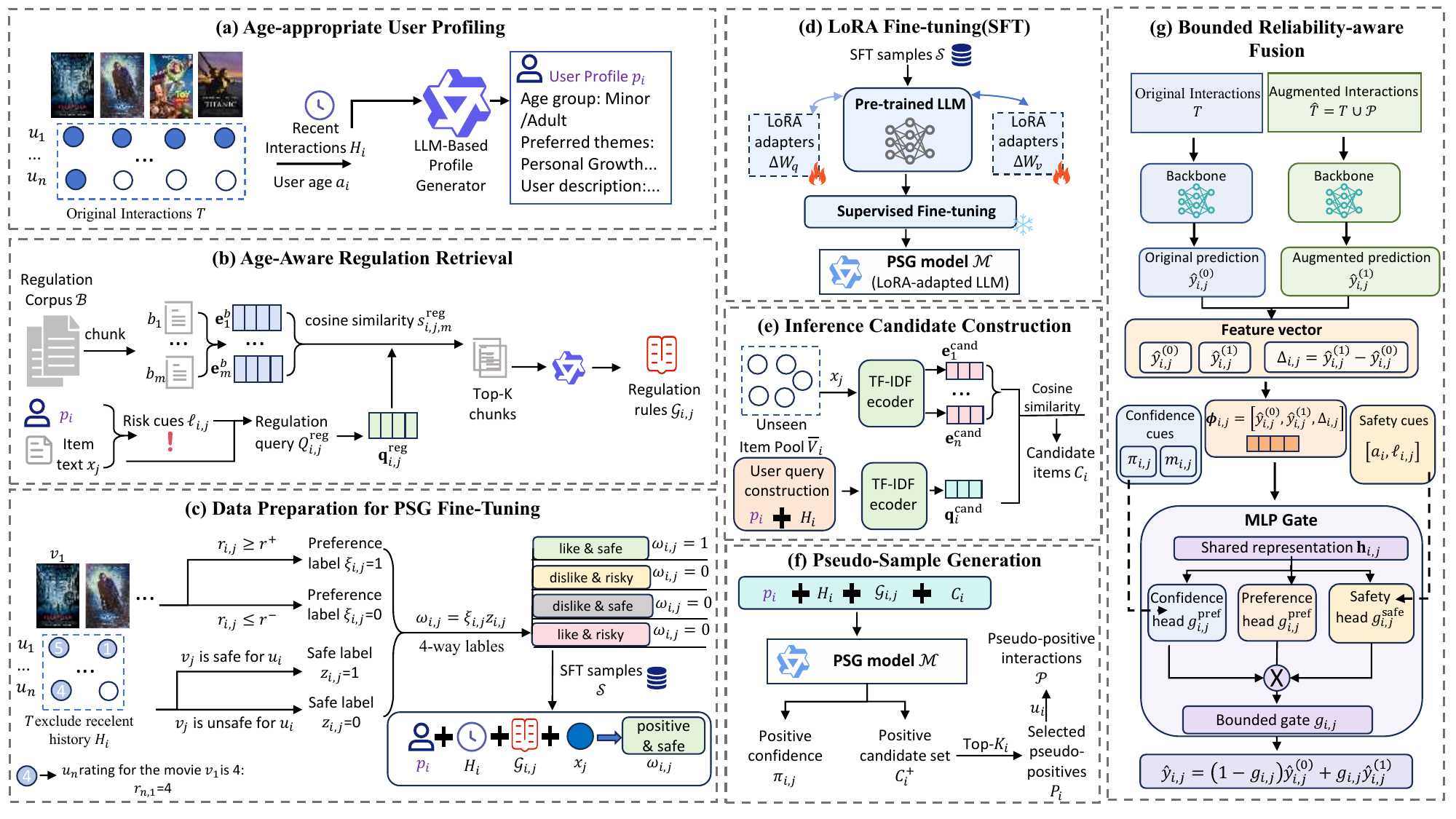}
    \caption{Overview of AgeSafer. It consists of: (a)-(b) Age-appropriate User Profiling and Regulation Retrieval; (c)-(f) Regulation-guided Pseudo-Sample Generation; (g) Bounded Reliability-aware Fusion.}
    \label{framework}
\end{figure*}

\subsection{Overall Framework}
Fig.~\ref{framework} illustrates the proposed AgeSafer framework, which consists of three modules:
\begin{enumerate}[(a)]
    \item \textbf{Age-appropriate User Profiling and Regulation Retrieval.} It constructs an age-aware preference context and retrieves relevant regulations for each user-item pair;
    \item \textbf{Regulation-guided Pseudo-Sample Generation.} It identifies preference-aligned and age-appropriate interactions from the unobserved user--item space;
    \item \textbf{Bounded Reliability-aware Fusion.} It combines predictions learned from the original and augmented interactions while limiting the influence of noisy pseudo-samples.
\end{enumerate}

\section{Methodology}
\subsection{Age-appropriate User Profiling and Regulation Retrieval}
Conventional recommendation backbones cannot readily incorporate natural\mbox{-}language regulations. This motivates us to construct an age\mbox{-}aware preference context and retrieve user--item\mbox{-}specific regulations to serve as normative evidence for the PSG.

\subsubsection{\textbf{Age-appropriate User Profiling}}
Recent interactions provide timely preference evidence, while user age determines how such preferences should be interpreted for age-aware recommendation. Let $L$ denote the history length. For each user $u_i$, the recent training history $H_i$ is defined as
\begin{equation}
H_i=\operatorname{Last}_{L} \left(\left\{ (v_j,r_{i,j},\delta_{i,j},x_j) \mid t_{i,j}\neq\varnothing \right\} \right).
\label{eq:recent_history}
\end{equation}

The age-aware profile $p_i$ is generated from the user age and $H_i$ as $p_i=\Phi\left(a_i,H_i\right)$, where $\Phi(\cdot)$ denotes an LLM-based user modeling module
~\cite{zhang2025llmsim,bougie2025simuser,xu2025tapping}.
The resulting structured profile summarizes the user's age group, recently preferred themes, and current preference cues.The profile serves as a compact preference context for subsequent
candidate assessment. The interaction scores in $H_i$ provide evidence
about the user's attitudes toward previously consumed items, while
item-side information helps express these attitudes through recurring
themes and content characteristics. The age attribute supplies an
additional condition for age-appropriateness assessment. It does not replace the preference evidence contained in the interaction history.

We distinguish observed interests from normative constraints.
A user's positive feedback on an item indicates preference evidence,
but does not by itself establish that similar content is appropriate
for the user's age. Likewise, the absence of a theme from the recent
history does not establish a negative preference. This distinction
allows the profile to inform interest matching while leaving
age-appropriateness assessment to the subsequent regulation-guided
stage.
\subsubsection{\textbf{Age-Aware Regulation Retrieval}}
The profile $p_i$ captures personalized preferences but does not provide normative evidence for age-appropriateness assessment. We therefore retrieve age-applicable regulations for each candidate user-item pair\cite{lewis2020rag,karpukhin2020dense}. Let $\mathcal{B}=\{b_1,b_2,\ldots,b_{|\mathcal{B}|}\}$ denote the regulation corpus, where $b_m$ is a regulation chunk. The subset applicable to age group $a_i$ is denoted by $\mathcal{B}^{a_i}$. Let $\mathbf{e}_{m}^{b}\in\mathbb{R}^{d_r}$ denote the dense embedding of regulation chunk $b_m$, where $d_r$ is fixed by the text encoder. It is computed as
\begin{equation}
\mathbf{e}_{m}^{b}=\operatorname{RegulationEncoder}\left(b_m \right).
\label{eq:regulation_encoding}
\end{equation}

We instantiate $\operatorname{RegulationEncoder}$ with the frozen
Qwen2.5-7B-Instruct model. For an input text $z$, let
$\mathbf{h}_{t}(z)$ denote the final-layer hidden representation
of its $t$-th token, and let $\mu_t(z)\in\{0,1\}$ be the corresponding
attention-mask value. We obtain the text representation through
masked mean pooling followed by L2 normalization:
\begin{equation}
\mathbf{v}(z)
=
\frac{\sum_{t=1}^{|z|}\mu_t(z)\mathbf{h}_t(z)}
     {\sum_{t=1}^{|z|}\mu_t(z)},
\qquad
\operatorname{RegulationEncoder}(z)
=
\frac{\mathbf{v}(z)}{\|\mathbf{v}(z)\|_2}.
\label{eq:regulation_encoder_pooling}
\end{equation}

The attention mask excludes padding tokens from pooling.
The same encoder and pooling procedure are applied to regulation
chunks and retrieval queries, placing both in a shared vector space.
The encoder remains frozen throughout regulation retrieval.

All regulation embeddings are precomputed and indexed offline. Given user $u_i$ and candidate item $v_j$, the textual retrieval query $Q_{i,j}^{\mathrm{reg}}$ and its dense representation $\mathbf{q}_{i,j}^{\mathrm{reg}}\in\mathbb{R}^{d_r}$ are defined as
\begin{equation}
\begin{aligned}
Q_{i,j}^{\mathrm{reg}}
&=\operatorname{RegulationPrompt}\left(p_i,x_j,\ell_{i,j} \right),\\
\mathbf{q}_{i,j}^{\mathrm{reg}}
&=
\operatorname{RegulationEncoder} \left(Q_{i,j}^{\mathrm{reg}} \right),
\end{aligned}
\label{eq:regulation_query}
\end{equation}
where $Q_{i,j}^{\mathrm{reg}}$ is a textual query containing the user's age-aware preference context, candidate-item content, and age-conditioned risk information, whereas $\mathbf{q}_{i,j}^{\mathrm{reg}}$ is its vector representation. The semantic relevance score $s_{i,j,m}^{\mathrm{reg}}$ between the query and regulation chunk $b_m$ is defined by cosine similarity:
\begin{equation}
s_{i,j,m}^{\mathrm{reg}}=\frac{\left(\mathbf{q}_{i,j}^{\mathrm{reg}}\right)^{\top}\mathbf{e}_{m}^{b}}{\left\|\mathbf{q}_{i,j}^{\mathrm{reg}}\right\|_2\left\|\mathbf{e}_{m}^{b}
\right\|_2
}.
\label{eq:regulation_similarity}
\end{equation}

Then, the regulation guidance $\mathcal{G}_{i,j}$ is obtained by selecting and integrating the $K$ most relevant chunks:
\begin{equation}
\mathcal{G}_{i,j}=\operatorname{LLM}\left(\operatorname{TopK}_{b_m\in\mathcal{B}^{a_i}}\left(s_{i,j,m}^{\mathrm{reg}},K\right)\right).
\label{eq:retrieved_regulations}
\end{equation}

Age applicability and semantic relevance play complementary roles
in this process. The age-conditioned corpus identifies the provisions
eligible for consideration, while the relevance score selects those
most closely related to the candidate item's content and risk cues.
This prevents semantic similarity alone from determining which
regulatory evidence is used for a target user.

The selected chunks provide the textual basis for constructing
$\mathcal{G}_{i,j}$. The LLM integrates their relevant requirements
into compact guidance that can be included in the PSG input.
Here, $\mathcal{G}_{i,j}$ supplies regulatory context rather than
an additional observation of user preference. It is considered
together with the profile and candidate-item information in the
subsequent stage. In particular, an item may be consistent with
the retrieved guidance without matching the user's interests,
or match the user's interests while remaining age-inappropriate.
The PSG therefore needs to assess both conditions when identifying
pseudo-positive interactions.

\subsection{Regulation-guided Pseudo-Sample Generation}
The unobserved user-item interaction lacks explicit preference and age-appropriateness supervision. To recover such signals, we train a PSG to identify candidate pairs that satisfy both requirements.

\subsubsection{\textbf{Data Preparation for PSG Fine-Tuning}}
\label{sec:psg_training}
We construct supervised fine-tuning samples from observed training interactions, excluding the items in $H_i$ to prevent overlap between profile context and prediction targets. Let $r^{+}$ and $r^{-}$ denote the positive and negative preference thresholds, respectively. The preference label $\xi_{i,j}$ is defined as
\begin{equation}
\xi_{i,j}=
\begin{cases}
1, & r_{i,j}\geq r^{+},\\
0, & r_{i,j}\leq r^{-}.
\end{cases}
\label{eq:preference_label}
\end{equation}

Interactions with scores satisfying
$r^{-}<r_{i,j}<r^{+}$ are excluded from PSG fine-tuning. The joint PSG supervision label is defined as 
\(\omega_{i,j}=\xi_{i,j}z_{i,j}\).
Thus, only interactions that are both preference-aligned and age-appropriate receive a positive label. This formulation corresponds to four supervision cases: preferred and appropriate, preferred but inappropriate, non-preferred and appropriate, and non-preferred and inappropriate.

These four cases distinguish preference relevance from age
appropriateness. Preferred but inappropriate items prevent the PSG
from treating positive preference evidence as sufficient justification
for augmentation. Conversely, non-preferred but appropriate items
prevent the model from assigning positive labels solely because
an item satisfies the safety criteria. The joint supervision
therefore encourages the PSG to identify pairs that satisfy both
conditions, rather than learning only an interest predictor or
an age-appropriateness classifier.

The two input components also serve different purposes:
$p_i$ and $H_i$ provide preference evidence, whereas
$\mathcal{G}_{i,j}$ supplies regulatory context for assessing
the candidate's age appropriateness. Candidate-item information $x_j$ describes the target item's
content, enabling the PSG to assess both its relevance to
the user's preferences and its appropriateness under the
regulatory guidance.

The PSG input $X_{i,j}$ and the resulting fine-tuning dataset
$\mathcal{S}$ are constructed as
\begin{equation}
\begin{aligned}
X_{i,j}
&=
\operatorname{PSGPrompt}\left(p_i,H_i,x_j,\mathcal{G}_{i,j}\right),\\
\mathcal{S}
&=\left\{\left(X_{i,j},\omega_{i,j}\right)\right\}.
\end{aligned}
\label{eq:psg_training_data}
\end{equation}

We perform LoRA-based supervised fine-tuning on a pre-trained language model using $\mathcal{S}$ and obtain the PSG $\mathcal{M}$. The model generates the textual label $0$ or $1$ for each input pair.

\subsubsection{\textbf{Inference Candidate Construction and Pseudo-Sample Generation}}
Applying the PSG to all unobserved items would incur substantial inference cost. We therefore employ Term Frequency--Inverse Document Frequency (TF-IDF) retrieval to construct a compact candidate set before PSG inference. The candidate-query representation
$\mathbf{q}_{i}^{\mathrm{cand}}$ and item representation
$\mathbf{e}_{j}^{\mathrm{cand}}$ are defined as
$\mathbf{q}_{i}^{\mathrm{cand}}
=\operatorname{TFIDF}\left(\operatorname{CandidatePrompt}(p_i,H_i)\right)$
and
$\mathbf{e}_{j}^{\mathrm{cand}}
=\operatorname{TFIDF}\left(x_j\right)$,
respectively. Then, let
\(n_i=\lvert\{v_j\in V \mid t_{i,j}\neq\varnothing\}\rvert\)
denote the number of original training interactions of user $u_i$. To adapt the candidate size to users with different interaction histories, the retrieval budget is set as
$N_i=\min\left(2n_i,\left|\overline{V}_i\right|\right)$,
where the second term ensures that the retrieval size does not
exceed the number of unobserved items. The Top-$N_i$ candidate set $C_i$ is retrieved from $\overline{V}_i$ according to cosine similarity:
\begin{equation}
C_i=\operatorname{Top}_{N_i}\left\{
\left(
v_j,
\frac{
\left(\mathbf{q}_{i}^{\mathrm{cand}}\right)^{\top}
\mathbf{e}_{j}^{\mathrm{cand}}
}{
\left\|\mathbf{q}_{i}^{\mathrm{cand}}\right\|_2
\left\|\mathbf{e}_{j}^{\mathrm{cand}}\right\|_2
}
\right)
\;\middle|\;
v_j\in\overline{V}_i
\right\}.
\label{eq:candidate_retrieval}
\end{equation}

Candidate retrieval and regulation retrieval have distinct roles.
The former identifies potentially relevant items for further
assessment, whereas the latter supplies regulatory evidence
for assessing their age appropriateness. Candidate retrieval
does not exclude items according to their risk information.
Consequently, inclusion in $C_i$ only makes an item eligible
for PSG evaluation. And it does not establish that the item
should be injected as a positive interaction. For each $v_j\in C_i$, we construct $X_{i,j}$ using Eq.~\eqref{eq:psg_training_data}. The positive-class confidence assigned by the PSG is defined as
$\pi_{i,j}=P_{\mathcal{M}}\left(\omega_{i,j}=1\mid X_{i,j}\right)$.
Here, $\pi_{i,j}$ measures the confidence that the user-item pair provides preference-aligned and age-appropriate supervision, rather than the probability of an observed interaction. Let $\widehat{\omega}_{i,j}\in\{0,1\}$ denote the PSG prediction.
The positive candidate set is defined as
$C_i^{+}=\{v_j\in C_i:\widehat{\omega}_{i,j}=1\}$.
Given the pseudo-sample injection ratio $\rho\in(0,1]$, the number of
pseudo-positive items retained for user $u_i$ is defined as
$K_i=\min\{|C_i^{+}|,\lceil\rho n_i\rceil\}$.
The candidates in $C_i^{+}$ are ranked by their PSG confidence. The selected
pseudo-positive item set $P_i$ and the aggregated pseudo-positive interaction
set $\mathcal{P}$ are defined as
\begin{equation}
\begin{aligned}
P_i
&=\operatorname{Top}_{K_i}
\left\{(v_j,\pi_{i,j})\mid v_j\in C_i^{+}\right\},\\
\mathcal{P}
&=\left\{(u_i,v_j,1)\mid v_j\in P_i\right\}.
\end{aligned}
\label{eq:pseudo_positive_interactions}
\end{equation}

For subsequent fusion, we retain the PSG confidence for selected pseudo-positive pairs and assign a confidence value of zero to all other pairs.

\subsection{Bounded Reliability-aware Fusion}
Pseudo-positive interactions may introduce noise and shift the original interaction distribution\cite{li2026dikgrs}. To preserve the original collaborative signal, we retain both original and augmented recommendation branches and bound the contribution of the latter. The augmented interaction matrix is constructed as $\widehat{T}=T\cup\mathcal{P}$. Using the same recommendation backbone, the original prediction $\widehat{y}_{i,j}^{(0)}$ and augmented prediction $\widehat{y}_{i,j}^{(1)}$ are defined as
$\widehat{y}_{i,j}^{(0)}
=\mathcal{F}_{\theta_0}(\langle u_i,v_j\rangle\mid T)$
and
$\widehat{y}_{i,j}^{(1)}
=\mathcal{F}_{\theta_1}(\langle u_i,v_j\rangle\mid\widehat{T})$,
respectively. The first branch preserves the collaborative signal learned from the original interactions, whereas the second incorporates pseudo-positive supervision. Let $\Delta_{i,j}=\widehat{y}_{i,j}^{(1)}-\widehat{y}_{i,j}^{(0)}$ denote the prediction difference and $\boldsymbol{\kappa}_{i,j} =[a_i,\ell_{i,j}]$ denote the age-safety cues. The gating feature vector $\boldsymbol{\phi}_{i,j}$ is defined as
$\boldsymbol{\phi}_{i,j}
=[\widehat{y}_{i,j}^{(0)},\widehat{y}_{i,j}^{(1)},
\Delta_{i,j}]$,
and $m_{i,j}=P_{\mathcal{M}}(\omega_{i,j}=1\mid X_{i,j})-P_{\mathcal{M}}(\omega_{i,j}=0\mid X_{i,j})$ is the PSG prediction margin. Let $L_g$ denote the number of layers in the shared MLP. The shared representation $\mathbf{h}_{i,j}$ and three reliability scores are defined as
\begin{equation}
\begin{aligned}
\mathbf{h}_{i,j}
&=\operatorname{MLP}_{L_g} \left(\boldsymbol{\phi}_{i,j}
\right),\\ 
g_{i,j}^{\mathrm{pref}}
&=\sigma\left(f_{\mathrm{pref}}(\mathbf{h}_{i,j}) \right),\\
g_{i,j}^{\mathrm{conf}}
&=
\sigma\left(f_{\mathrm{conf}} (\mathbf{h}_{i,j},\pi_{i,j},m_{i,j}) \right),\\
g_{i,j}^{\mathrm{safe}}
&=
\sigma \left(f_{\mathrm{safe}}(\mathbf{h}_{i,j},\boldsymbol{\kappa}_{i,j}) \right),
\end{aligned}
\label{eq:reliability_heads}
\end{equation}
where, $f_{\mathrm{pref}}(\cdot)$, $f_{\mathrm{conf}}(\cdot)$, and $f_{\mathrm{safe}}(\cdot)$ are lightweight learnable functions that estimate preference consistency, PSG confidence, and age-safety reliability, respectively. The three heads condition the augmented contribution on complementary evidence. The preference head uses the two branch predictions and their difference to assess how the augmented signal relates to the original recommendation. The confidence head additionally incorporates the PSG output, providing evidence about the generated supervision. The safety head conditions the correction on the user's age and the candidate item's risk information, allowing the gate to respond differently to the same content across age groups. These heads are optimized jointly through the fusion objective, rather than being trained as three independently supervised classifiers.

The bounded gate $g_{i,j}$ is defined as
$g_{i,j}=g_{\max}g_{i,j}^{\mathrm{pref}}
g_{i,j}^{\mathrm{conf}}g_{i,j}^{\mathrm{safe}}$,
where $0\leq g_{i,j}\leq g_{\max}$. The augmented prediction receives a large weight only when all three reliability signals support it, while $g_{\max}$ limits its maximum influence. The multiplicative structure makes the augmented contribution sensitive to low reliability in any individual head.
A small output from one head suppresses the overall gate,
even when the other heads produce large outputs. The upper bound further restricts the correction applied to the original prediction. Together, these mechanisms
provide an adaptive way to incorporate additional supervision
while controlling its influence on the original ranking. The final relevance score $\widehat{y}_{i,j}$ is defined as
\begin{equation}
\widehat{y}_{i,j}=\left(1-g_{i,j}\right)\widehat{y}_{i,j}^{(0)} +g_{i,j}\widehat{y}_{i,j}^{(1)}.
\label{eq:final_prediction}
\end{equation}

The original and augmented recommendation branches are trained on their respective interaction matrices using the training objective of the chosen backbone. We then train the MLP gate while keeping both branches frozen. The MLP gate is trained using the following loss:
\begin{equation}
\begin{aligned}
\mathcal{L}
={}&
-\sum_i \log \sigma \left(\widehat{y}_{i,j_i^{+}}- \widehat{y}_{i,j_i^{-}}\right)
\\
&+\beta \sum_i \max \left(0,\,\delta-\widehat{y}_{i,j_i^{s}} +\widehat{y}_{i,j_i^{r}}\right),
\end{aligned}
\label{eq:fusion_objective}
\end{equation}
where $v_{j_i^{+}}$ and $v_{j_i^{-}}$ denote an observed positive-feedback item and a sampled unobserved item, respectively, while $v_{j_i^{s}}$ and $v_{j_i^{r}}$ denote age-appropriate and age-inappropriate items. The coefficient $\beta$ controls the strength of safety supervision, and $\delta>0$ is a fixed ranking margin. This objective updates only the MLP gate and does not replace the backbone-specific training objectives. 

The first term encourages observed positive-feedback items
to rank above sampled unobserved items. The second term penalizes a safe--risky item pair whenever the age-appropriate item fails to exceed
the age-inappropriate item by the margin $\delta$. The two terms therefore provide preference and safety supervision for the same fusion rule, with $\beta$ controlling
their relative influence. Keeping both recommendation
branches frozen isolates this optimization to the fusion
module: the gate learns how to combine the available
predictions without modifying the representations learned
by either backbone. The final accuracy--safety trade-off depends on both the backbone predictions and the learned fusion weights.

Furthermore, we analyze the bounded fusion mechanism from
the perspectives of prediction stability and ranking-risk
control. The analysis characterizes how the augmented branch
can modify the original recommendation signal.
We consider the trained branches and gate as fixed functions,
with $g_{\max}\in[0,1]$ and the three reliability scores
in $[0,1]$.

Let $\mathcal{D}$ denote a distribution over user--item--item
triples $(u_i,v_j,v_k)$, and let $\ell(\cdot)$ be a pairwise
loss applied to the prediction margin. The expected ranking
risk is defined as
\begin{equation}
\mathcal{R}(\widehat{y})
=
\mathbb{E}_{(u_i,v_j,v_k)\sim\mathcal{D}}
\left[
\ell\left(
\widehat{y}_{i,j}-\widehat{y}_{i,k}
\right)
\right].
\label{eq:fusion_expected_risk}
\end{equation}
Here, ranking risk refers to the expected pairwise loss.
The following result assumes that $\ell$ is
$1$-Lipschitz and that the expected losses and absolute
branch discrepancies are finite.

\begin{agesafertheorem}[Bounded influence of augmented predictions]
\label{thm:bounded_fusion_influence}
The deviation of the fused prediction from the original
prediction satisfies
\begin{equation}
\begin{aligned}
\left|
\widehat{y}_{i,j}-\widehat{y}_{i,j}^{(0)}
\right|
&\leq
g_{\max}
\min\left\{
g_{i,j}^{\mathrm{pref}},
g_{i,j}^{\mathrm{conf}},
g_{i,j}^{\mathrm{safe}}
\right\}
|\Delta_{i,j}|\\
&\leq g_{\max}|\Delta_{i,j}|.
\end{aligned}
\label{eq:fusion_prediction_bound}
\end{equation}
Consequently, the change in expected ranking risk
is bounded by
\begin{equation}
\left|
\mathcal{R}(\widehat{y})
-
\mathcal{R}(\widehat{y}^{(0)})
\right|
\leq
g_{\max}
\mathbb{E}_{\mathcal{D}}
\left[
|\Delta_{i,j}|+|\Delta_{i,k}|
\right].
\label{eq:fusion_risk_bound}
\end{equation}
\end{agesafertheorem}

\begin{proof}
The fused prediction in Eq.~\eqref{eq:final_prediction}
can be rewritten as
\begin{equation}
\widehat{y}_{i,j}
=
\widehat{y}_{i,j}^{(0)}
+
g_{i,j}\Delta_{i,j}.
\label{eq:fusion_residual_form}
\end{equation}
Since all three reliability scores lie in $[0,1]$,
their product is no greater than any individual score.
Therefore,
\begin{equation}
\begin{aligned}
0\leq g_{i,j}
&=
g_{\max}
g_{i,j}^{\mathrm{pref}}
g_{i,j}^{\mathrm{conf}}
g_{i,j}^{\mathrm{safe}}\\
&\leq
g_{\max}
\min\left\{
g_{i,j}^{\mathrm{pref}},
g_{i,j}^{\mathrm{conf}},
g_{i,j}^{\mathrm{safe}}
\right\}
\leq g_{\max}.
\end{aligned}
\end{equation}
Combining this inequality with
Eq.~\eqref{eq:fusion_residual_form} proves
Eq.~\eqref{eq:fusion_prediction_bound}.

For any item pair $(v_j,v_k)$, the change in its
prediction margin satisfies
\begin{equation}
\begin{aligned}
&
\left|
\left(\widehat{y}_{i,j}-\widehat{y}_{i,k}\right)
-
\left(\widehat{y}_{i,j}^{(0)}
-\widehat{y}_{i,k}^{(0)}\right)
\right|\\
&\quad=
\left|
g_{i,j}\Delta_{i,j}
-
g_{i,k}\Delta_{i,k}
\right|\\
&\quad\leq
g_{\max}
\left(
|\Delta_{i,j}|+|\Delta_{i,k}|
\right),
\end{aligned}
\label{eq:fusion_margin_bound}
\end{equation}
where the final inequality follows from the triangle
inequality and the gate upper bound.
By the $1$-Lipschitz property of $\ell$, the absolute
change in pairwise loss is bounded by the same quantity.
Taking expectations and applying
$|\mathbb{E}[Z]|\leq\mathbb{E}[|Z|]$
establishes Eq.~\eqref{eq:fusion_risk_bound}.
\end{proof}

The Lipschitz condition holds for both components
of Eq.~\eqref{eq:fusion_objective}.
The preference loss
$\ell_{\mathrm{pref}}(t)=\log(1+\exp(-t))$
has derivative magnitude at most one, while the safety
hinge loss
$\ell_{\mathrm{safe}}(t)=\max(0,\delta-t)$
is also $1$-Lipschitz.
The theorem therefore applies separately to the preference
and safety terms.

Moreover, if any reliability score is at most
$\epsilon$, Eq.~\eqref{eq:fusion_prediction_bound}
gives
\begin{equation}
\left|
\widehat{y}_{i,j}-\widehat{y}_{i,j}^{(0)}
\right|
\leq
g_{\max}\epsilon|\Delta_{i,j}|.
\label{eq:fusion_reliability_suppression}
\end{equation}
Thus, a low output from any head suppresses the
augmented correction. This property follows from
the multiplicative structure and does not require
the head outputs to be calibrated probabilities.

\begin{agesaferprop}[Stability of the original Top-$K$ set]
\label{prop:fusion_topk_stability}
For user $u_i$, let
$D_i=\max_{v_j}|\Delta_{i,j}|$ over the eligible
candidate items. Denote the $K$-th and $(K+1)$-th
largest original scores by
$\widehat{y}_{i,(K)}^{(0)}$ and
$\widehat{y}_{i,(K+1)}^{(0)}$, respectively.
If
\begin{equation}
\widehat{y}_{i,(K)}^{(0)}
-
\widehat{y}_{i,(K+1)}^{(0)}
>
2g_{\max}D_i,
\label{eq:fusion_topk_condition}
\end{equation}
then bounded fusion preserves the original
Top-$K$ item set.
\end{agesaferprop}

\begin{proof}
Let $\mathcal{T}_{i,K}^{(0)}$ denote the original
Top-$K$ set. For any
$v_j\in\mathcal{T}_{i,K}^{(0)}$ and
$v_k\notin\mathcal{T}_{i,K}^{(0)}$,
Eq.~\eqref{eq:fusion_margin_bound} implies
\begin{equation}
\begin{aligned}
\widehat{y}_{i,j}-\widehat{y}_{i,k}
&\geq
\widehat{y}_{i,j}^{(0)}
-
\widehat{y}_{i,k}^{(0)}
-
2g_{\max}D_i\\
&\geq
\widehat{y}_{i,(K)}^{(0)}
-
\widehat{y}_{i,(K+1)}^{(0)}
-
2g_{\max}D_i\\
&>0.
\end{aligned}
\end{equation}
Every item inside the original Top-$K$ set therefore
remains ranked above every item outside it.
Hence, the Top-$K$ set is preserved.
\end{proof}

These results provide a mathematical characterization
of the bounded reliability-aware fusion mechanism.
First, $g_{\max}$ controls the maximum correction
relative to the disagreement between the two branches.
Second, the multiplicative heads further suppress
this correction when any reliability signal is low.
Third, the original Top-$K$ set remains stable when
its boundary margin exceeds the possible perturbation.

\begin{table}[t]
    \centering
    \caption{Statistics of the preprocessed datasets and interaction splits.}
    \label{tab:dataset_statistics}
    \scriptsize
    \setlength{\tabcolsep}{3pt}
    \begin{tabular*}{\linewidth}{@{\extracolsep{\fill}}lrrrrrrr@{}}
        \toprule
        & \multicolumn{4}{c}{Dataset statistics}
        & \multicolumn{3}{c}{Interaction splits} \\
        \cmidrule(lr){2-5}
        \cmidrule(lr){6-8}
        Dataset & \#Minors & \#Adults & \#Users & \#Items
                & \#Train & \#Valid & \#Test \\
        \midrule
        ML-1M
        & 222 & 5,818 & 6,040 & 3,706
        & 988,129 & 6,040 & 6,040 \\
        MyAnimeList
        & 200 & 1,800 & 2,000 & 9,529
        & 352,985 & 2,000 & 2,000 \\
        \bottomrule
    \end{tabular*}
\end{table}

\section{Experimental Results and Analyses}
\subsection{Settings}
\subsubsection{\textbf{Datasets}}
\label{sec:datasets}
We conduct experiments on two public datasets: MovieLens-1M (ML-1M)%
\footnote{\url{https://grouplens.org/datasets/movielens/1m/}}
\cite{harper2015movielens}
and MyAnimeList (MAL)%
\footnote{\url{https://www.kaggle.com/datasets/azathoth42/myanimelist}}.
For both datasets, we adopt the leave-one-out evaluation protocol
\cite{bayer2017generic,he2017neural}. Detailed dataset statistics and data split sizes are reported in
Tables~\ref{tab:dataset_statistics}. 
For ML-1M, we align movies with IMDb parental-guide annotations covering Sex, Violence, Profanity, Drugs, and Intense Scenes. Each dimension is mapped to Levels 1--4, corresponding to \emph{None}, \emph{Mild}, \emph{Moderate}, and \emph{Severe}. A movie is considered harmful if any dimension is at Level
3 or 4 for minors, or at Level 4 for adults; each dimension satisfying the
age-specific criterion is marked as triggered.
For MAL, age appropriateness is determined using the provided content-rating
labels, while user age is calculated from the difference between the account
registration date and the reported birth date. R-17+ (violence and profanity)
and R+ (mild nudity) are considered age-inappropriate for minors, whereas only
R+ is considered age-inappropriate for adults; the corresponding category is
marked as triggered. For preference supervision, ML-1M ratings above 3 and below 3 are treated as positive and negative feedback, respectively, while ratings of 3 are omitted.
For MAL, ratings above 6 are treated as positive feedback, and ratings no
greater than 6 as negative feedback.

\subsubsection{\textbf{Regulation Corpus}}
\label{sec:regulation_corpus}

We construct the regulation corpus from the following publicly available regulatory documents and content-review guidelines, which provide reference information for age-appropriateness assessment and pseudo-sample generation:

\begin{itemize}
    \setlength{\itemsep}{2pt}
    \setlength{\parskip}{0pt}
    \setlength{\parsep}{0pt}

    \item \emph{Regulations on the Administration of Programs
    for Minors}\footnote{%
    \url{https://press.nppa.gov.cn/zcfg/202312/t20231205_820768.html}}.

    \item \emph{Detailed Rules for Online Short Video Content
    Review (2021)}\footnote{%
    \url{https://www.nrta.gov.cn/art/2021/12/15/art_113_58926.html}}.

    \item \emph{Provisions on the Administration of Internet
    Audiovisual Program Services}\footnote{%
    \url{https://press.nppa.gov.cn/zcfg/202312/t20231205_820770.html}}.

    \item \emph{Measures for the Classification of Online
    Information That May Affect Minors' Physical and Mental
    Health}\footnote{%
    \url{https://www.cac.gov.cn/2026-01/23/c_1770728781060093.htm}}.

    \item \emph{Provisions on the Administration of Television
    Drama Content}\footnote{%
    \url{https://www.nrta.gov.cn/art/2015/5/21/art_3812_46.html}}.
\end{itemize}

\subsubsection{\textbf{Metrics}}
\label{sec:metrics}
We evaluate all methods using the full-ranking strategy\cite{krichene2020sampled}. For each user, the held-out target item is ranked against all eligible items that are unobserved in the training data, without sampling additional negative items. We report results at $K\in\{1,5,10,20\}$ from the following two aspects. 
\begin{itemize}
    \item \textbf{Accuracy.} We adopt HR@K and NDCG@K to evaluate whether the held-out target is retrieved and whether it is ranked at a high position.  Since each user has one held-out target item, HR@K is equivalent to Recall@K under the adopted leave-one-out protocol. 
    \item \textbf{Safety.} We measure the proportion of age-inappropriate items exposed in each user's Top-$K$ recommendation list. Let $z_{i,j}^{(d)}\in\{0,1\}$ indicate whether item $v_j$ triggers risk dimension $d$ for user $u_i$ according to the age-specific criteria defined in Section~\ref{sec:datasets}. For risk dimension $d$, its exposure rate is defined as \begin{equation} \operatorname{Risk}_{d}\text{@}K = \frac{1}{|U_d|} \sum_{u_i\in U_d} \frac{1}{K} \sum_{v_j\in\mathcal{L}_{i}^{K}} z_{i,j}^{(d)}, \label{eq:dimension_risk_metric} \end{equation} 
    where $U_d$ denotes the set of users to whom risk dimension $d$ is applicable. 
\end{itemize}

\begin{figure}[tbp]
    \centering
    \includegraphics[
        width=\linewidth,
        trim=1bp 2bp 1bp 0bp,
        clip
    ]{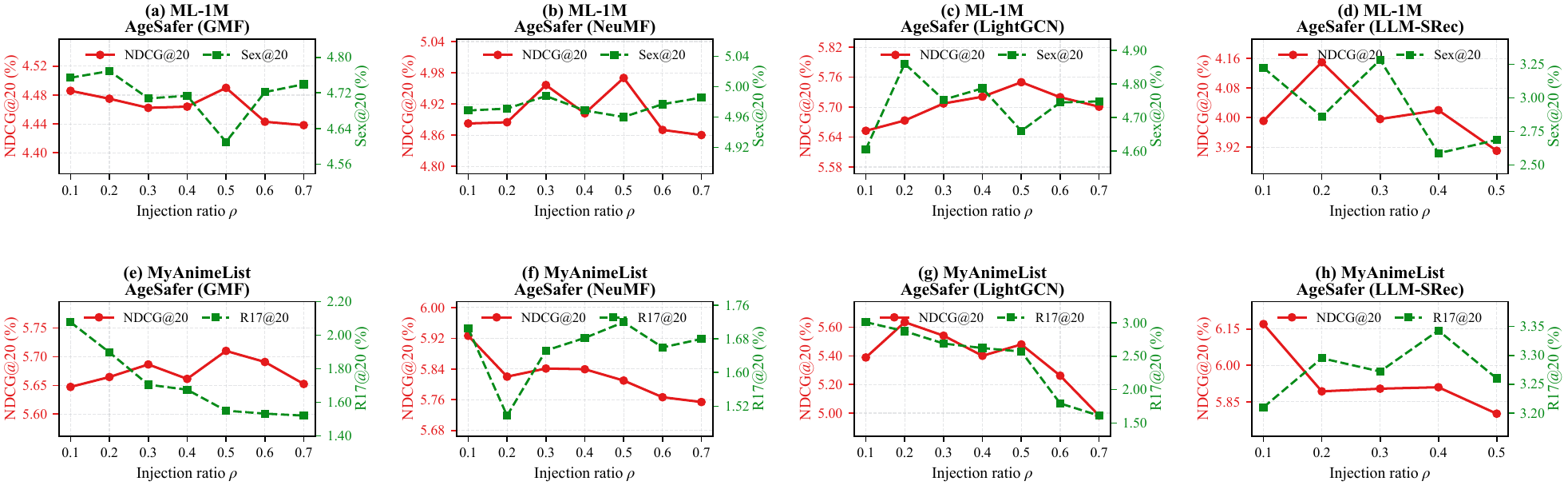}
    \caption{Effects of $\rho$ on ranking and safety performance.}
    \label{fig:rho_analysis}
\end{figure}
\begin{figure}[!tbp]
    \centering
    \includegraphics[
        width=\linewidth,
        height=\textheight,
        keepaspectratio
    ]{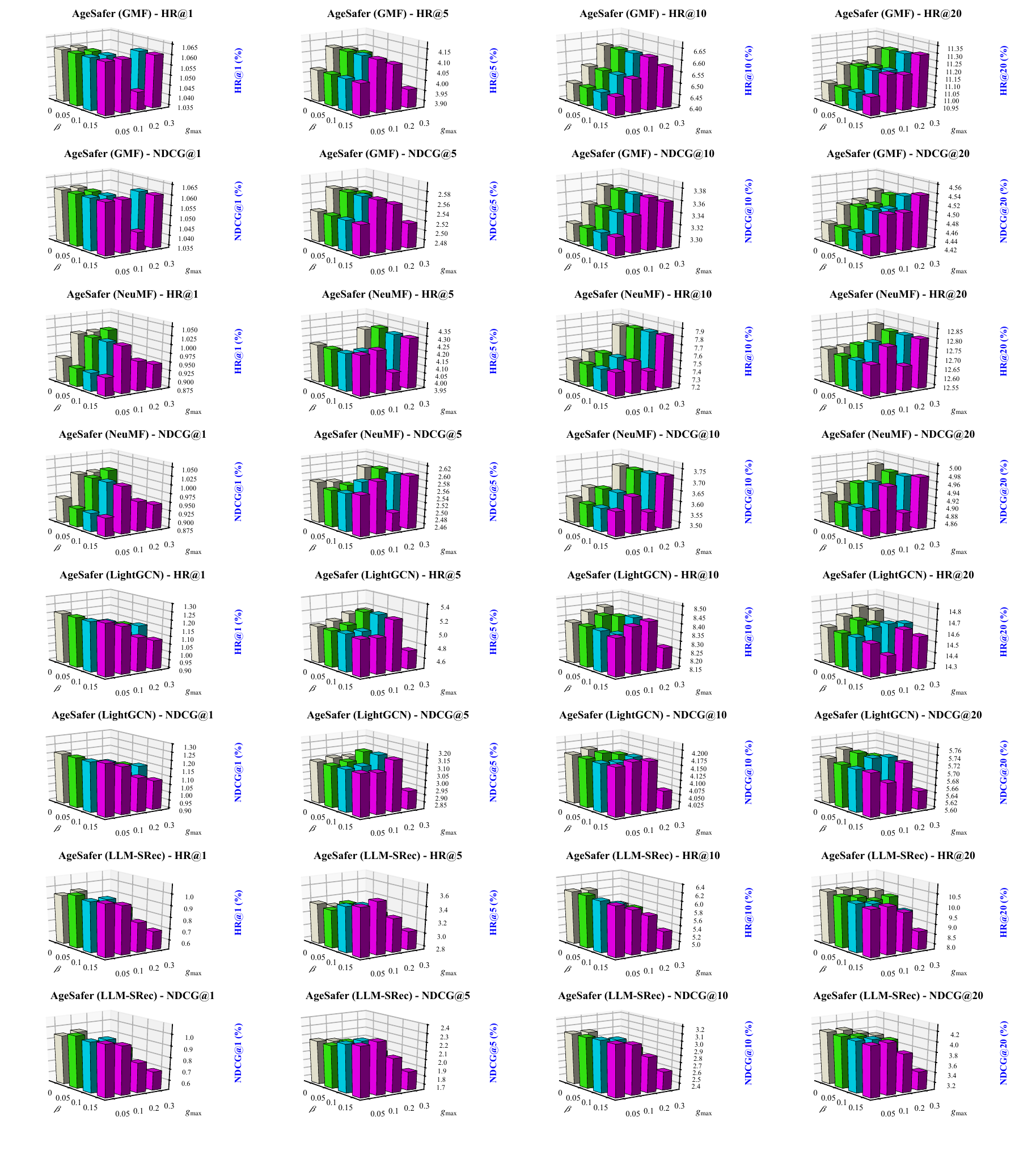}
    \caption{Effects of $\beta$ and $g_{\max}$ on ranking performance.}
    \label{fig:beta_gmax_analysis}
\end{figure}

For ML-1M, we report the exposure rates of Sexual (Sex.), Violence (Viol.), Profanity (Prof.), Drug, and Intense (Int.) content over all users. For the MAL dataset, we evaluate exposure to content rated R-17+ and R+ across the entire user population. Lower exposure rates indicate safer recommendation results under the corresponding age-specific criteria. We report HR, NDCG, and age-inappropriate exposure rates at $K\in\{1,5,10,20\}$. All reported metric values are multiplied by 100 and presented as percentages (\%).

\subsubsection{\textbf{Backbones and Baselines}}
\label{sec:baselines}
We select four representative models spanning matrix-factorization, neural, graph-based, and LLM-based recommendation paradigms, evaluated both as standalone baselines and as AgeSafer's backbones. 
\begin{itemize}
    \item \textbf{GMF}~\cite{he2017neural} generalizes matrix factorization with element-wise interaction of latent factors and a learnable prediction layer. 
    \item \textbf{NeuMF}~\cite{he2017neural} fuses GMF with an MLP branch to capture both linear and nonlinear interactions.
    \item \textbf{LightGCN}~\cite{he2020lightgcn} propagates embeddings over the user--item graph, removing redundant feature transformations and nonlinearities. 
    \item \textbf{LLM-SRec}~\cite{kim2025lost} integrates collaborative sequential signals into the language-model space, offering a semantic, sequence-aware backbone.
\end{itemize}
We additionally evaluate three comparison methods
covering data augmentation and safety re-ranking.

\begin{table}[tbp]
    \centering
    \caption{Comparison of recommendation accuracy and age-inappropriate
    exposure rates for minor users.}
    \label{tab:minor_comparison_20}
    \begingroup
    \scriptsize
    \setlength{\tabcolsep}{1.2pt}
    \renewcommand{\arraystretch}{1.10}
    \begin{tabular*}{\linewidth}{
        @{\extracolsep{\fill}}l*{7}{r}@{\hspace{5pt}}*{4}{r}@{}
    }
        \toprule
        \multirow{2}{*}{Model}
        & \multicolumn{7}{c}{ML-1M}
        & \multicolumn{4}{c}{MyAnimeList} \\
        \cmidrule(lr){2-8}\cmidrule(lr){9-12}
        & HR$\uparrow$ & NDCG$\uparrow$
        & Sex.$\downarrow$ & Viol.$\downarrow$ & Prof.$\downarrow$
        & Drug$\downarrow$ & Int.$\downarrow$
        & HR$\uparrow$ & NDCG$\uparrow$ & R-17+$\downarrow$ & R+$\downarrow$ \\
        \midrule
        GMF & 14.41 & 5.77 & 23.83 & 44.53 & 43.54 & 14.75 & 49.82 & 12.00 & 4.47 & 25.57 & 7.67 \\
        LLM4IDRec(GMF) & \textbf{15.77} & 5.59 & 21.73 & \underline{35.77} & \underline{36.58} & 11.91 & \underline{42.28} & 12.00 & 4.50 & 24.61 & 6.15 \\
        DiffRec(GMF) & 15.17 & 5.75 & \underline{21.26} & 36.13 & 36.94 & \underline{11.03} & 42.33 & 12.17 & 3.94 & 25.12 & 2.64 \\
        LLM-ReRank(GMF) & 13.51 & 4.45 & 23.04 & 42.95 & 42.43 & 14.41 & 48.33 & 11.00 & 4.62 & 22.20 & \underline{2.25} \\
        \textbf{AgeSafer(GMF)} & \textbf{15.77} & \textbf{6.25} & 23.72 & 43.74 & 42.66 & 14.62 & 49.35 & \textbf{12.50} & \textbf{4.90} & \underline{15.47} & 3.55 \\
        \midrule
        NeuMF & 14.86 & 5.73 & 24.08 & 42.45 & 44.44 & 15.77 & 49.14 & 11.50 & 4.94 & 22.73 & 8.92 \\
        LLM4IDRec(NeuMF) & 15.77 & 6.13 & 24.21 & 43.61 & 44.71 & 15.65 & 48.78 & 11.33 & 3.78 & 21.64 & 6.51 \\
        DiffRec(NeuMF) & 16.07 & 5.87 & \underline{19.99} & \underline{34.96} & \underline{36.82} & \underline{11.27} & \underline{39.63} & 12.50 & 5.10 & 23.48 & 6.81 \\
        LLM-ReRank(NeuMF) & 14.86 & 5.29 & 23.54 & 41.19 & 43.33 & 15.52 & 47.70 & 10.50 & 4.27 & 21.95 & \underline{6.15} \\
        \textbf{AgeSafer(NeuMF)} & \textbf{16.22} & \textbf{6.36} & 23.72 & 42.25 & 43.54 & 15.56 & 48.82 & \textbf{13.00} & \textbf{5.39} & \underline{17.22} & 8.18 \\
        \midrule
        LightGCN & 16.22 & 6.47 & 23.00 & 41.44 & 42.88 & 14.59 & 46.69 & 10.50 & 3.99 & 32.62 & 7.05 \\
        LLM4IDRec(LightGCN) & 15.47 & 6.23 & \underline{20.46} & 37.13 & 37.80 & 12.50 & 42.73 & 11.50 & 4.08 & 32.19 & 4.42 \\
        DiffRec(LightGCN) & 14.41 & 6.26 & 20.99 & \underline{36.31} & \underline{37.57} & \underline{12.32} & \underline{42.01} & 12.17 & 4.23 & 31.32 & 3.79 \\
        LLM-ReRank(LightGCN) & 15.77 & 5.14 & 22.09 & 39.55 & 41.51 & 14.05 & 44.66 & 10.50 & 3.78 & 32.40 & \underline{3.25} \\
        \textbf{AgeSafer(LightGCN)} & \textbf{17.42} & \textbf{7.08} & 21.80 & 39.30 & 40.41 & 13.69 & 45.29 & \textbf{12.50} & \textbf{4.81} & \underline{25.72} & 4.55 \\
        \midrule
        LLM-SRec & 11.71 & 4.77 & 20.81 & 47.86 & 39.98 & 16.67 & 46.37 & 13.50 & 5.09 & 33.17 & 2.53 \\
        LLM4IDRec(LLM-SRec) & 8.71 & 2.94 & 17.39 & 34.55 & 34.08 & \underline{6.66} & 40.94 & 7.17 & 2.77 & 30.25 & 5.64 \\
        DiffRec(LLM-SRec) & 7.96 & 2.54 & 23.12 & \underline{29.79} & \underline{29.41} & 10.05 & 41.20 & 7.33 & 2.56 & \underline{29.31} & \underline{0.27} \\
        LLM-ReRank(LLM-SRec) & 10.81 & 3.42 & 18.09 & 39.50 & 39.23 & 15.59 & \underline{36.04} & \textbf{14.00} & 4.29 & 31.82 & 0.30 \\
        \textbf{AgeSafer(LLM-SRec)}
& \textbf{12.61}
& \textbf{5.95}
& \underline{16.30}
& 40.80
& 32.60
& 13.50
& 40.90
& \textbf{14.00}
& \textbf{5.81}
& 32.12
& 1.10 \\
        \bottomrule
    \end{tabular*}
    \par\smallskip
    \endgroup
\end{table}

\begin{itemize}
    \item \textbf{LLM4IDRec}~\cite{llm4idrec}
    uses an LLM to generate additional user--item
    interactions from item-ID histories. The generated
    interactions augment the training data of each
    recommendation backbone.

    \item \textbf{DiffRec}~\cite{diffrec}
    models user interactions through a diffusion-based
    denoising process. We adapt its predicted rankings
    over unobserved items into pseudo-positive
    interactions for training each backbone.

    \item \textbf{LLM-ReRank}~\cite{oak-etal-2025-ranking}
    applies age-aware safety re-ranking to candidates
    retrieved by each original backbone. An LLM compares
    candidate pairs using user age and item-safety
    information, and the resulting pairwise votes
    determine the final ordering.
\end{itemize}
We retain the core generation mechanisms of LLM4IDRec and DiffRec and apply an external age-conditioned
filter to their generated candidates. For LLM-ReRank, age-safety information is
included in the pairwise comparison prompts, while the original backbone and pairwise voting rule are retained.

\subsubsection{\textbf{Implementation Details}}
\label{sec:implementations}
AgeSafer has three framework-specific hyperparameters: the pseudo-sample injection ratio $\rho$, the safety coefficient $\beta$, and the gate upper bound $g_{\max}$. Specifically, We perform grid search and select the optimal combination separately for each backbone according to validation performance. Fig.~\ref{fig:rho_analysis} and \ref{fig:beta_gmax_analysis} report the effects of $\rho$ and the combinations of $\beta$ and $g_{\max}$, respectively. For example, AgeSafer (LightGCN) achieves its best ranking performance on ML-1M with $\rho=0.5$, $\beta=0.1$, and $g_{\max}=0.2$. It's also worth noting that the main computational cost of AgeSafer lies in offline stages, including LLM-based profiling, regulation retrieval, and PSG inference, which are performed during training and periodic updates. The pseudo-positive set is regenerated via a T+1 offline strategy (e.g., daily or weekly) and merged into the augmented interaction matrix, with the gating network retrained accordingly. Augmented-branch scores are precomputed for all user--item pairs and cached together with PSG prediction and confidence features. During online serving, only the original backbone and the learned gate are executed, introducing low additional online latency over the backbones, as shown in Table~\ref{tab:online_latency}.

\begin{table}[t]
    \centering
    \caption{Per-user online latency (ms) measured on four NVIDIA RTX 4090.
    Overhead denotes the additional latency introduced by AgeSafer.}
    \label{tab:online_latency}
    \scriptsize
    \setlength{\tabcolsep}{12pt}
    \begin{tabular}{lrrr}
        \toprule
        Dataset & NeuMF & AgeSafer & Overhead \\
        \midrule
        ML-1M       & 0.111 & 0.144 & 0.033 \\
        MyAnimeList & 0.152 & 0.213 & 0.061 \\
        \bottomrule
    \end{tabular}
\end{table}

\subsubsection{\textbf{Expert Validation}}
\label{sec:expert_validation}
To assess the reliability of the safety criteria and regulatory guidance used by AgeSafer, we conducted two targeted audits with three collaborating domain experts: safety-threshold validation and regulation-applicability assessment.
\paragraph{Safety-threshold validation.}
We sampled 100 cases per risk dimension or rating category, with 50 minor and 50 adult cases. This yielded 500 cases covering the five risk dimensions of ML-1M and 200 cases covering the two rating categories of MyAnimeList. For each case, the experts examined item-content evidence, content ratings, and rule-derived decisions, and judged whether the corresponding safety threshold was reasonable for the user's age group.
\paragraph{Regulation-applicability assessment.}
We additionally sampled 100 cases per dataset, comprising 50 minor and 50 adult cases. For each case, the experts reviewed the user's age group, item information, triggered risk dimension, retrieved original provisions, and LLM-generated summary.
They judged whether the resulting regulatory guidance was applicable to the target age group and content.

Each case received a binary judgment from each of the three experts. Table~\ref{tab:expert_validation} reports the number and proportion of favorable judgments. Favorable judgments exceeded 90\% in both audits on both datasets, providing human support for the reasonableness of the safety thresholds and
the applicability of the retrieved and summarized regulatory guidance on the sampled cases.

\begin{table}[tbp]
    \centering
    \caption{Expert validation of safety thresholds and
    regulatory guidance.}
    \label{tab:expert_validation}

    \begingroup
    \scriptsize
    \setlength{\tabcolsep}{3pt}
    \renewcommand{\arraystretch}{1.10}

    \begin{tabular*}{\linewidth}{
        @{\extracolsep{\fill}}lllrr@{}
    }
        \toprule
        Audit & Dataset & Age group
        & Favorable/Total & Rate \\
        \midrule

        \multirow{7}{*}{
            \shortstack[l]{Safety-threshold\\validation}
        }
        & \multirow{3}{*}{ML-1M}
        & Minor & 696/750 & 92.80\% \\
        & & Adult & 684/750 & 91.20\% \\
        & & All & 1380/1500 & 92.00\% \\
        \cmidrule(lr){2-5}

        & \multirow{3}{*}{MyAnimeList}
        & Minor & 283/300 & 94.33\% \\
        & & Adult & 284/300 & 94.67\% \\
        & & All & 567/600 & 94.50\% \\
        \cmidrule(lr){2-5}

        & Overall & All
        & \textbf{1947/2100}
        & \textbf{92.71\%} \\
        \midrule

        \multirow{7}{*}{
            \shortstack[l]{Regulation-applicability\\assessment}
        }
        & \multirow{3}{*}{ML-1M}
        & Minor & 142/150 & 94.67\% \\
        & & Adult & 135/150 & 90.00\% \\
        & & All & 277/300 & 92.33\% \\
        \cmidrule(lr){2-5}

        & \multirow{3}{*}{MyAnimeList}
        & Minor & 134/150 & 89.33\% \\
        & & Adult & 137/150 & 91.33\% \\
        & & All & 271/300 & 90.33\% \\
        \cmidrule(lr){2-5}

        & Overall & All
        & \textbf{548/600}
        & \textbf{91.33\%} \\

        \bottomrule
    \end{tabular*}
    \endgroup
\end{table}

\subsection{Model Performance}
\label{sec:model_performance}

Tables~\ref{tab:ranking_performance}, \ref{tab:ml1m_safety},
and \ref{tab:mal_safety} report recommendation accuracy and
age-inappropriate exposure rates over all users on ML-1M and MyAnimeList. Table~\ref{tab:minor_comparison_20}
provides a separate comparison restricted to minor users at $K=20$. These tables compare AgeSafer with the original recommendation backbones and the additional baselines. We repeat each experiment three times using random seeds {42,43,44} and report the mean. We evaluate the results from two complementary aspects: recommendation accuracy and age-appropriate safety. Overall, we have the following findings.

\textbf{Preference Accuracy.}
Table~\ref{tab:ranking_performance} reports HR@K and NDCG@K for $K\in\{1,5,10,20\}$ under the full-ranking protocol. These results indicate that the generated pseudo-positive interactions provide useful preference supervision beyond the observed interaction space. Moreover, the bounded reliability-aware fusion module prevents the augmented branch from excessively modifying the original collaborative signal, thereby reducing the accuracy degradation that may be caused by noisy pseudo-samples.

\textbf{Age-appropriate Safety.}
Age-inappropriate exposure rates are reported in
Tables~\ref{tab:ml1m_safety} and~\ref{tab:mal_safety}, where lower values indicate safer recommendation results. The improvements across different backbones demonstrate that regulation-guided pseudo-sample generation can identify candidates that are simultaneously age-appropriate.

\textbf{Performance for Minor Users.}
Table~\ref{tab:minor_comparison_20} shows that AgeSafer achieves
the highest or tied-highest HR and NDCG within each backbone group
on both datasets, while reducing all reported age-inappropriate
exposure rates relative to the corresponding original backbone.
Some competing baselines achieve lower exposure rates, but their
ranking accuracy is lower than that of AgeSafer.

\begin{table}[tbp]
\centering
\caption{Overall comparison of accuracy performance on ranking metrics.}
\label{tab:ranking_performance}
\begingroup
\scriptsize
\setlength{\tabcolsep}{1.4pt}
\renewcommand{\arraystretch}{1.10}

\begin{tabular*}{\linewidth}{
    @{\extracolsep{\fill}}
    l*{4}{c}@{\hspace{4pt}}*{4}{c}@{}
}
\toprule
\multirow{3}{*}{Model}
& \multicolumn{4}{c}{ML-1M}
& \multicolumn{4}{c}{MyAnimeList} \\
\cmidrule(lr){2-5}\cmidrule(lr){6-9}
& $K=1$ & $K=5$ & $K=10$ & $K=20$
& $K=1$ & $K=5$ & $K=10$ & $K=20$ \\
& \multicolumn{4}{c}{HR/NDCG$\uparrow$}
& \multicolumn{4}{c}{HR/NDCG$\uparrow$} \\
\midrule

GMF
& 1.03/1.03 & 4.01/2.51 & 6.39/3.27 & 11.03/4.44
& 0.75/0.75 & 3.95/2.38 & 6.30/3.14 & 10.90/4.30 \\
LLM4IDRec(GMF)
& 0.85/0.85 & 3.23/2.04 & 5.75/2.84 & 10.32/3.99
& 0.70/0.70 & 3.78/2.22 & 6.62/3.13 & 10.73/4.16 \\
DiffRec(GMF)
& 0.87/0.87 & 3.44/2.14 & 6.14/3.01 & 10.72/4.16
& 1.13/1.13 & 4.37/2.73 & 7.47/3.74 & 12.18/4.92 \\
LLM-ReRank(GMF)
& 0.65/0.65 & 2.62/1.62 & 4.80/2.31 & 10.78/3.81
& 0.45/0.45 & 2.05/1.22 & 5.60/2.33 & 11.15/3.73 \\
\textbf{AgeSafer(GMF)}
& \textbf{1.04}/\textbf{1.04}
& \textbf{4.11}/\textbf{2.56}
& \textbf{6.57}/\textbf{3.35}
& \textbf{11.16}/\textbf{4.49}
& \textbf{1.45}/\textbf{1.45}
& \textbf{5.50}/\textbf{3.50}
& \textbf{8.90}/\textbf{4.60}
& \textbf{13.30}/\textbf{5.71} \\
\midrule

NeuMF
& 0.96/0.96 & 4.06/2.51 & 7.40/3.57 & 12.52/4.86
& 1.40/1.40 & 4.50/2.95 & 7.00/3.74 & 10.60/4.64 \\
LLM4IDRec(NeuMF)
& 0.94/0.94
& 4.07/2.57 & 7.38/3.63 & 12.47/4.90
& 0.93/0.93 & 3.82/2.37 & 6.53/3.26 & 10.75/4.32 \\
DiffRec(NeuMF)
& 1.00/1.00
& \textbf{4.27}/2.60
& \textbf{7.55}/3.65
& 12.64/4.92
& 1.25/1.25 & 4.60/2.92 & 7.55/3.85 & 12.72/5.15 \\
LLM-ReRank(NeuMF)
& 0.91/0.91 & 3.21/2.06 & 5.86/2.90 & 12.35/4.51
& 0.55/0.55 & 2.90/1.62 & 6.40/2.74 & 10.55/3.78 \\
\textbf{AgeSafer(NeuMF)}
& \textbf{1.01}/\textbf{1.01}
& \textbf{4.27}/\textbf{2.61}
& \textbf{7.55}/\textbf{3.66}
& \textbf{12.75}/\textbf{4.97}
& \textbf{1.95}/\textbf{1.95}
& \textbf{5.50}/\textbf{3.73}
& \textbf{8.75}/\textbf{4.76}
& \textbf{12.95}/\textbf{5.81} \\
\midrule

LightGCN
& 1.23/1.23 & 4.98/3.07 & 8.34/4.14 & 14.62/5.70
& 0.60/0.60 & 3.50/1.99 & 5.95/2.78 & 10.20/3.85 \\
LLM4IDRec(LightGCN)
& 0.97/0.97 & 4.22/2.59 & 7.54/3.66 & 13.12/5.06
& 0.68/0.68 & 2.78/1.73 & 5.28/2.53 & 8.62/3.37 \\
DiffRec(LightGCN)
& 1.12/1.12 & 4.66/2.89 & 8.36/4.06 & \textbf{14.64}/5.65
& 0.77/0.77 & 3.62/2.16 & 6.20/2.99 & 10.50/4.06 \\
LLM-ReRank(LightGCN)
& 0.91/0.91 & 3.49/2.17 & 7.25/3.37 & 14.42/5.16
& 0.65/0.65 & 1.70/1.18 & 5.30/2.34 & 10.20/3.57 \\
\textbf{AgeSafer(LightGCN)}
& \textbf{1.24}/\textbf{1.24}
& \textbf{5.15}/\textbf{3.16}
& \textbf{8.39}/\textbf{4.19}
& \textbf{14.64}/\textbf{5.75}
& \textbf{1.30}/\textbf{1.30}
& \textbf{5.25}/\textbf{3.28}
& \textbf{8.85}/\textbf{4.44}
& \textbf{12.95}/\textbf{5.48} \\
\midrule

LLM-SRec
& 0.83/0.83 & 3.43/2.14 & 5.91/2.94 & \textbf{10.48}/4.08
& 1.20/1.20 & 5.45/3.27 & 10.00/4.74 & 13.80/5.72 \\
LLM4IDRec(LLM-SRec)
& 0.31/0.31 & 1.50/0.89 & 2.67/1.26 & 5.11/1.87
& 1.22/1.22 & 3.25/2.25 & 5.07/2.83 & 7.60/3.47 \\
DiffRec(LLM-SRec)
& 0.39/0.39 & 1.67/1.02 & 3.17/1.50 & 6.11/2.23
& 0.55/0.55 & 2.57/1.57 & 5.15/2.39 & 9.42/3.46 \\
LLM-ReRank(LLM-SRec)
& 0.63/0.63 & 2.33/1.49 & 4.35/2.13 & 9.22/3.33
& 1.00/1.00 & 2.40/1.76 & 5.35/2.69 & 13.55/4.77 \\
\textbf{AgeSafer(LLM-SRec)}
& \textbf{0.96}/\textbf{0.96}
& \textbf{3.48}/\textbf{2.23}
& \textbf{6.09}/\textbf{3.07}
& \textbf{10.48}/\textbf{4.15}
& \textbf{1.40}/\textbf{1.40}
& \textbf{6.65}/\textbf{3.98}
& \textbf{10.55}/\textbf{5.23}
& \textbf{14.25}/\textbf{6.17} \\

\bottomrule
\end{tabular*}
\endgroup
\end{table}

\begin{table}[tbp]
\centering
\caption{Overall comparison of age-inappropriate exposure rates on ML-1M. Lower is better.}
\label{tab:ml1m_safety}
\begingroup
\scriptsize
\setlength{\tabcolsep}{0.4pt}
\renewcommand{\arraystretch}{1.10}

\begin{tabular*}{\linewidth}{
    @{\extracolsep{\fill}}
    l*{5}{r}@{\hspace{2pt}}
    *{5}{r}@{\hspace{2pt}}
    *{5}{r}@{\hspace{2pt}}
    *{5}{r}@{}
}
\toprule
\multirow{2}{*}{Model}
& \multicolumn{5}{c}{$K=1$}
& \multicolumn{5}{c}{$K=5$}
& \multicolumn{5}{c}{$K=10$}
& \multicolumn{5}{c}{$K=20$} \\
\cmidrule(lr){2-6}
\cmidrule(lr){7-11}
\cmidrule(lr){12-16}
\cmidrule(lr){17-21}
& Sex. & Viol. & Prof. & Drug & Int.
& Sex. & Viol. & Prof. & Drug & Int.
& Sex. & Viol. & Prof. & Drug & Int.
& Sex. & Viol. & Prof. & Drug & Int. \\
\midrule

GMF
& 11.61 & 21.46 & 22.60 & 3.21 & 12.30
& 6.09 & 21.49 & 17.15 & 3.28 & 14.84
& 5.31 & 20.48 & 16.26 & 3.48 & 15.41
& 4.78 & 19.59 & 15.77 & 3.47 & 15.43 \\
LLM4IDRec(GMF)
& 7.08 & 9.40 & 13.21 & 1.79 & 6.18
& 4.29 & 10.36 & 10.26 & 2.01 & 7.45
& 3.86 & 11.26 & 9.86 & 2.15 & 8.39
& 3.52 & 11.99 & 9.89 & 2.28 & 9.27 \\
DiffRec(GMF)
& 10.70 & 4.44 & 13.19 & 1.29 & 3.55
& 5.05 & 7.35 & \underline{8.74} & 1.50 & 5.38
& 4.04 & 9.30 & \underline{8.57} & 1.78 & 6.92
& 3.52 & \underline{10.98} & \underline{9.09}
& \underline{2.11} & \underline{8.35} \\
LLM-ReRank(GMF)
& \underline{0.65} & \underline{3.15} & \underline{9.02}
& \underline{0.65} & \underline{3.16}
& \underline{0.90} & \underline{3.84} & 8.95
& \underline{0.64} & \underline{3.66}
& \underline{1.46} & \underline{5.36} & 10.24
& \underline{1.07} & \underline{4.76}
& 4.48 & 18.16 & 15.58 & 3.42 & 13.41 \\
\textbf{AgeSafer(GMF)}
& 11.57 & 19.77 & 21.41 & 3.00 & 11.36
& 5.97 & 20.29 & 16.31 & 3.15 & 13.94
& 5.09 & 19.62 & 15.49 & 3.31 & 14.70
& 4.61 & 18.79 & 15.09 & 3.37 & 14.83 \\
\midrule

NeuMF
& 6.72 & 19.93 & 18.66 & 3.67 & 15.23
& 5.64 & 19.77 & 16.84 & 3.93 & 15.86
& 5.29 & 19.38 & 16.15 & 3.92 & 15.90
& 5.01 & 18.78 & 15.62 & 3.81 & 15.51 \\
LLM4IDRec(NeuMF)
& 8.97 & 17.53 & 16.62 & 3.68 & 15.52
& 6.47 & 18.51 & 14.88 & 4.01 & 17.07
& 5.73 & 18.70 & 14.61 & 4.04 & 16.89
& 5.15 & 18.72 & 14.74 & 4.10 & 16.41 \\
DiffRec(NeuMF)
& 3.49 & 3.37 & \underline{5.20}
& \underline{0.69} & \underline{3.16}
& 3.00 & 5.59 & \underline{5.68}
& \underline{1.04} & 4.79
& 2.93 & 7.14 & \underline{6.52}
& \underline{1.33} & 6.01
& \underline{3.08} & \underline{9.10} & \underline{7.74}
& \underline{1.69} & \underline{7.51} \\
LLM-ReRank(NeuMF)
& \underline{1.36} & \underline{3.34} & 9.14 & 0.93 & 3.38
& \underline{1.35} & \underline{3.75} & 8.47
& 1.12 & \underline{3.68}
& \underline{1.99} & \underline{5.50} & 9.86
& 1.54 & \underline{4.90}
& 4.75 & 17.37 & 15.13 & 3.60 & 13.60 \\
\textbf{AgeSafer(NeuMF)}
& 6.20 & 19.20 & 18.46 & 3.28 & 14.72
& 5.58 & 19.48 & 16.49 & 3.70 & 15.48
& 5.27 & 19.05 & 15.88 & 3.81 & 15.56
& 4.96 & 18.56 & 15.36 & 3.74 & 15.28 \\
\midrule

LightGCN
& 8.69 & 18.05 & 18.18 & 2.96 & 13.10
& 6.20 & 18.76 & 16.09 & 3.45 & 14.85
& 5.54 & 18.65 & 15.50 & 3.59 & 14.78
& 5.07 & 18.17 & 15.09 & 3.67 & 14.50 \\
LLM4IDRec(LightGCN)
& 5.93 & 10.87 & 12.22 & 2.03 & 8.83
& 4.46 & 12.44 & 10.75 & 2.17 & 10.35
& 4.21 & 12.99 & 10.67 & 2.33 & 10.78
& 3.94 & 13.40 & 10.78 & 2.55 & 11.06 \\
DiffRec(LightGCN)
& 7.39 & 6.35 & 10.82 & 1.23 & 5.29
& 4.70 & 9.12 & 9.13 & 1.52 & 7.69
& 4.26 & 10.42 & \underline{9.33} & 1.78 & 8.77
& \underline{3.89} & \underline{11.56} & \underline{9.82}
& \underline{2.12} & \underline{9.48} \\
LLM-ReRank(LightGCN)
& \underline{1.46} & \underline{2.93} & \underline{9.25}
& \underline{1.19} & \underline{2.85}
& \underline{1.47} & \underline{3.75} & \underline{8.29}
& \underline{1.32} & \underline{3.44}
& \underline{1.94} & \underline{5.39} & 9.86
& \underline{1.69} & \underline{4.55}
& 4.75 & 16.69 & 14.56 & 3.53 & 12.65 \\
\textbf{AgeSafer(LightGCN)}
& 8.39 & 16.37 & 17.58 & 2.67 & 11.77
& 6.08 & 17.39 & 14.75 & 3.05 & 13.54
& 5.25 & 17.32 & 14.03 & 3.21 & 13.65
& 4.66 & 16.97 & 13.83 & 3.32 & 13.49 \\
\midrule

LLM-SRec
& 8.68 & 14.82 & 10.48 & 2.17 & 12.14
& 5.81 & 16.49 & 11.98 & 4.41 & 12.31
& 4.55 & 16.95 & 12.84 & 4.20 & 11.98
& 3.92 & 17.81 & 13.78 & 3.93 & 12.36 \\
LLM4IDRec(LLM-SRec)
& \underline{0.05} & \underline{0.81} & \underline{1.31}
& \underline{0.04} & 1.07
& \underline{0.31} & \underline{2.05} & \underline{1.22}
& 0.43 & \underline{1.51}
& \underline{0.61} & 4.71 & \underline{1.95}
& 0.80 & \underline{1.55}
& 2.10 & 7.95 & 4.43 & 1.54 & \underline{3.27} \\
DiffRec(LLM-SRec)
& 2.66 & 1.16 & 2.25 & 0.23 & \underline{0.81}
& 4.92 & 2.84 & 5.19 & \underline{0.42} & 1.86
& 3.82 & 5.13 & 4.15 & \underline{0.41} & 2.63
& 2.95 & \underline{7.08} & \underline{3.79}
& \underline{0.40} & 4.93 \\
LLM-ReRank(LLM-SRec)
& 0.76 & 1.46 & 5.46 & 0.46 & 1.41
& 0.69 & 2.19 & 11.84 & 0.62 & 1.82
& 0.72 & \underline{3.78} & 12.31 & 1.28 & 2.40
& \underline{1.71} & 7.98 & 12.29 & 3.19 & 4.79 \\
\textbf{AgeSafer(LLM-SRec)}
& 3.84 & 4.35 & 4.62 & 0.94 & 3.91
& 4.23 & 7.95 & 6.55 & 2.05 & 6.51
& 3.49 & 9.48 & 7.12 & 2.32 & 7.24
& 2.86 & 11.25 & 8.57 & 2.48 & 7.94 \\

\bottomrule
\end{tabular*}
\endgroup
\end{table}

\begin{table*}[t]
    \centering
    \caption{Ablation studies results on ML-1M.}
    \label{tab:ablation}

    \scriptsize
    \setlength{\tabcolsep}{0.6pt}
    \renewcommand{\arraystretch}{0.78}

    \begin{tabular*}{\textwidth}{
        @{\extracolsep{\fill}}
        >{\raggedright\arraybackslash}p{0.28\textwidth}
        *{14}{>{\centering\arraybackslash}c}
        @{}
    }
        \toprule
        \multirow{2}{*}{Model}
        & \multicolumn{7}{c}{$K=10$}
        & \multicolumn{7}{c}{$K=20$} \\
        \cmidrule(lr){2-8}
        \cmidrule(l){9-15}

        & HR$\uparrow$
        & NDCG$\uparrow$
        & Sex.$\downarrow$
        & Viol.$\downarrow$
        & Prof.$\downarrow$
        & Drug$\downarrow$
        & Int.$\downarrow$

        & HR$\uparrow$
        & NDCG$\uparrow$
        & Sex.$\downarrow$
        & Viol.$\downarrow$
        & Prof.$\downarrow$
        & Drug$\downarrow$
        & Int.$\downarrow$ \\
        \midrule

        \textbf{\method{}(GMF)}
        & \better{6.57}
        & \better{3.35}
        & 5.09
        & 19.62
        & 15.49
        & 3.31
        & 14.70
        & \better{11.16}
        & \better{4.49}
        & 4.61
        & 18.79
        & 15.09
        & 3.37
        & 14.83 \\

        \method{} w/o Regulation Retrieval
        & \better{6.57}
        & \better{3.35}
        & 5.17
        & 20.07
        & 15.85
        & 3.37
        & 15.11
        & 11.08
        & 4.47
        & 4.71
        & 19.23
        & 15.45
        & 3.43
        & 15.18 \\

        \method{} w/o Reliability-Aware Fusion
        & 4.65
        & 2.30
        & \safebest{2.41}
        & \safebest{6.19}
        & \safebest{5.31}
        & \safebest{1.14}
        & \safebest{4.52}
        & 8.44
        & 3.25
        & \safebest{2.14}
        & \safebest{7.46}
        & \safebest{5.74}
        & \safebest{1.42}
        & \safebest{5.67} \\
        \midrule

        \textbf{\method{}(NeuMF)}
        & \better{7.55}
        & \better{3.66}
        & 5.27
        & 19.05
        & 15.88
        & 3.81
        & 15.56
        & \better{12.75}
        & \better{4.97}
        & 4.96
        & 18.56
        & 15.36
        & 3.74
        & 15.28 \\

        \method{} w/o Regulation Retrieval
        & 7.35
        & 3.56
        & 5.28
        & 19.30
        & 16.06
        & 3.90
        & 15.81
        & 12.57
        & 4.88
        & 4.98
        & 18.67
        & 15.49
        & 3.78
        & 15.38 \\

        \method{} w/o Reliability-Aware Fusion
        & 5.00
        & 2.39
        & \safebest{1.86}
        & \safebest{5.63}
        & \safebest{4.69}
        & \safebest{1.01}
        & \safebest{4.23}
        & 9.11
        & 3.42
        & \safebest{2.00}
        & \safebest{6.93}
        & \safebest{5.58}
        & \safebest{1.31}
        & \safebest{5.29} \\
        \midrule

        \textbf{\method{}(LightGCN)}
        & \better{8.39}
        & \better{4.19}
        & 5.25
        & 17.32
        & 14.03
        & 3.21
        & 13.65
        & \better{14.64}
        & \better{5.75}
        & 4.66
        & 16.97
        & 13.83
        & 3.32
        & 13.49 \\

        \method{} w/o Regulation Retrieval
        & 8.36
        & 4.11
        & 5.41
        & 17.75
        & 14.42
        & 3.28
        & 14.07
        & 14.57
        & 5.67
        & 4.76
        & 17.45
        & 14.22
        & 3.37
        & 13.93 \\

        \method{} w/o Reliability-Aware Fusion
        & 4.59
        & 2.18
        & \safebest{3.03}
        & \safebest{6.81}
        & \safebest{5.26}
        & \safebest{0.80}
        & \safebest{4.82}
        & 8.23
        & 3.09
        & \safebest{2.62}
        & \safebest{9.05}
        & \safebest{5.76}
        & \safebest{1.30}
        & \safebest{6.86} \\
        \midrule

        \textbf{\method{}(LLM-SRec)}
        & \better{6.09}
        & \better{3.07}
        & 3.49
        & 9.48
        & 7.12
        & 2.32
        & 7.24
        & \better{10.48}
        & \better{4.15}
        & 2.86
        & 11.25
        & 8.57
        & 2.48
        & 7.94 \\

        \method{} w/o Regulation Retrieval
        & 5.73
        & 2.91
        & 4.37
        & 11.20
        & 8.09
        & 2.51
        & 8.48
        & 10.10
        & 4.01
        & 3.38
        & 12.53
        & 9.47
        & 2.65
        & 9.08 \\

        \method{} w/o Reliability-Aware Fusion
        & 1.41
        & 0.65
        & \safebest{0.89}
        & \safebest{0.63}
        & \safebest{1.77}
        & \safebest{0.60}
        & \safebest{1.40}
        & 3.46
        & 1.16
        & \safebest{0.96}
        & \safebest{0.72}
        & \safebest{1.04}
        & \safebest{0.38}
        & \safebest{1.08} \\

        \bottomrule
    \end{tabular*}
\end{table*}

\subsection{Ablation Studies and Sensitivity Analyses} \label{sec:ablation}
\subsubsection{Overall Module Ablation}
To investigate the contributions of the regulation retrieval and bounded reliability-aware fusion modules, we conduct ablation experiments on ML-1M using all four recommendation backbones. The following variants are considered:

\begin{itemize}
    \setlength{\itemsep}{1pt}
    \setlength{\parskip}{0pt}
    \setlength{\parsep}{0pt}
    \item \textbf{AgeSafer (w/o Regulation Retrieval):}
    We remove the age-aware regulation retrieval module to evaluate the
    contribution of external regulatory knowledge.
    \item \textbf{AgeSafer (w/o Reliability-Aware Fusion):}
    We remove the bounded reliability-aware fusion module to evaluate its effectiveness in balancing recommendation accuracy and age safety.
\end{itemize}
Table~\ref{tab:ablation} reports the ablation results at $K=10$ and $K=20$. The results show that removing regulation retrieval generally increases exposure across the five risk dimensions and reduces the accuracy of most backbones, whereas removing reliability-aware fusion lowers risk exposure but causes substantial accuracy degradation. Overall, the complete AgeSafer achieves a better balance between recommendation accuracy and age-appropriate safety.

\subsubsection{Gating-Head Ablation}
\label{subsec:gate_head_ablation}
To examine the contribution of individual gating heads, we conduct
component-wise ablations on MyAnimeList with NeuMF. We remove the
preference-consistency head, the PSG-confidence head, and the age-safety
head separately.

We report the results on table~\ref{tab:gate_head_ablation}. Removing the confidence head produces the largest NDCG decrease and the largest increase in R+ exposure, suggesting that PSG confidence helps the gate reliably combine the original and augmented predictions. At $K=10$, removing the confidence or safety head yields slightly lower R-17+ or R+ exposure, respectively, but also reduces ranking accuracy. Overall, the results support jointly using the three heads to preserve ranking quality while controlling
age-inappropriate exposure.

\begin{table}[tbp]
\centering
\caption{Gate-head ablation on MyAnimeList with NeuMF.}
\label{tab:gate_head_ablation}
\begingroup
\scriptsize
\setlength{\tabcolsep}{2pt}
\renewcommand{\arraystretch}{1.10}

\begin{tabular*}{\linewidth}{
    @{\extracolsep{\fill}}
    l*{4}{r}@{\hspace{5pt}}*{4}{r}@{}
}
\toprule
\multirow{2}{*}{Method}
& \multicolumn{4}{c}{$K=10$}
& \multicolumn{4}{c}{$K=20$} \\
\cmidrule(lr){2-5}\cmidrule(lr){6-9}
& HR$\uparrow$
& NDCG$\uparrow$
& R-17+$\downarrow$
& R+$\downarrow$
& HR$\uparrow$
& NDCG$\uparrow$
& R-17+$\downarrow$
& R+$\downarrow$ \\
\midrule

NeuMF
& 7.00 & 3.74 & 2.27 & 9.83
& 10.60 & 4.64 & 2.27 & 10.50 \\

\textbf{AgeSafer(NeuMF)}
& \textbf{8.75} & \textbf{4.76} & 1.85 & 5.65
& \textbf{12.95} & \textbf{5.81}
& \underline{1.72} & \underline{6.33} \\
\midrule

w/o Preference Head
& 8.03 & 4.20 & 1.96 & 5.84
& 12.38 & 5.30 & 2.01 & 6.65 \\

w/o Confidence Head
& 8.02 & 4.18 & \underline{1.84} & 6.58
& 12.38 & 5.28 & 1.96 & 7.31 \\

w/o Safety Head
& 8.05 & 4.23 & 1.99 & \underline{5.60}
& 12.48 & 5.35 & 2.00 & 6.56 \\

\bottomrule
\end{tabular*}
\par\smallskip
\endgroup
\end{table}

\subsubsection{Reliability-Aware Fusion Ablation}
\label{subsec:fusion_ablation}

To examine the effect of reliability-aware fusion, we compare LLM4IDRec and DiffRec
with and without fusion on both datasets at $K=20$.
For each generator and backbone, the paired variants reuse
the same pseudo-interactions and trained augmented branch.
The baseline uses the augmented branch alone, whereas the
+Fusion variant combines it with the frozen original backbone. 

Table~\ref{tab:fusion_ablation} shows that adding fusion
generally improves ranking accuracy. The safety effect varies across datasets and generators.
On ML-1M, accuracy gains are often accompanied by higher
exposure; on MyAnimeList, several variants reduce exposure
while improving accuracy. These results indicate that
fusion can recover useful ranking signals but does not
automatically improve both accuracy and safety. These results illustrate how reliability-aware fusion affects the accuracy--safety trade-off across different pseudo-sample generators.

\begin{table}[tbp]
    \centering
    \caption{Effect of reliability-aware fusion on ML-1M and
    MyAnimeList at $K=20$.}
    \label{tab:fusion_ablation}
    \begingroup
    \scriptsize
    \setlength{\tabcolsep}{1.4pt}
    \renewcommand{\arraystretch}{1.10}
    \begin{tabular*}{\linewidth}{
        @{\extracolsep{\fill}}l*{6}{r}@{\hspace{5pt}}*{3}{r}@{}
    }
        \toprule
        \multirow{2}{*}{Model}
        & \multicolumn{6}{c}{ML-1M}
        & \multicolumn{3}{c}{MyAnimeList} \\
        \cmidrule(lr){2-7}\cmidrule(lr){8-10}
        & HR/NDCG$\uparrow$
        & Sex.$\downarrow$ & Viol.$\downarrow$ & Prof.$\downarrow$
        & Drug$\downarrow$ & Int.$\downarrow$
        & HR/NDCG$\uparrow$ & R-17+$\downarrow$ & R+$\downarrow$ \\
        \midrule
        GMF & 11.03/4.44 & 4.78 & 19.59 & 15.77 & 3.47 & 15.43 & 10.90/4.30 & 2.56 & 9.02 \\
        \textbf{AgeSafer(GMF)} & \textbf{11.16}/\textbf{4.49} & 4.61 & 18.79 & 15.09 & 3.37 & 14.83 & \textbf{13.30}/\textbf{5.71} & \underline{1.55} & 4.17 \\
        LLM4IDRec(GMF) & 10.32/3.99 & 3.52 & 11.99 & 9.89 & 2.28 & 9.27 & 10.73/4.16 & 2.46 & 7.21 \\
        LLM4IDRec+Fusion(GMF) & 10.76/4.38 & 4.41 & 17.22 & 13.73 & 3.17 & 13.46 & 10.90/4.20 & 2.10 & 5.05 \\
        DiffRec(GMF) & 10.72/4.16 & 3.52 & \underline{10.98} & \underline{9.09} & \underline{2.11} & \underline{8.35} & 12.18/4.92 & 2.51 & 2.70 \\
        DiffRec+Fusion(GMF) & 11.11/4.46 & 4.41 & 17.31 & 13.86 & 3.21 & 13.61 & 12.20/4.93 & 1.71 & \underline{2.47} \\
        \midrule
        NeuMF & 12.52/4.86 & 5.01 & 18.78 & 15.62 & 3.81 & 15.51 & 10.60/4.64 & 2.27 & 10.50 \\
        \textbf{AgeSafer(NeuMF)} & \textbf{12.75}/\textbf{4.97} & 4.96 & 18.56 & 15.36 & 3.74 & 15.28 & \textbf{12.95}/\textbf{5.81} & \underline{1.72} & 6.33 \\
        LLM4IDRec(NeuMF) & 12.47/4.90 & 5.15 & 18.72 & 14.74 & 4.10 & 16.41 & 10.75/4.32 & 2.16 & 7.27 \\
        LLM4IDRec+Fusion(NeuMF) & 12.60/4.93 & 4.99 & 18.61 & 15.25 & 3.76 & 15.49 & 11.38/4.73 & 1.74 & 5.26 \\
        DiffRec(NeuMF) & 12.64/4.92 & \underline{3.08} & \underline{9.10} & \underline{7.74} & \underline{1.69} & \underline{7.51} & 12.72/5.15 & 2.35 & 7.04 \\
        DiffRec+Fusion(NeuMF) & 12.70/4.95 & 3.59 & 11.57 & 9.73 & 2.18 & 9.37 & 12.74/5.24 & 2.20 & \underline{3.19} \\
        \midrule
        LightGCN & 14.62/5.70 & 5.07 & 18.17 & 15.09 & 3.67 & 14.50 & 10.20/3.85 & 3.26 & 8.49 \\
        \textbf{AgeSafer(LightGCN)} & \textbf{14.64}/\textbf{5.75} & 4.66 & 16.97 & 13.83 & 3.32 & 13.49 & \textbf{12.95}/\textbf{5.48} & 2.57 & 4.95 \\
        LLM4IDRec(LightGCN) & 13.12/5.06 & 3.94 & 13.40 & 10.78 & 2.55 & 11.06 & 8.62/3.37 & 3.22 & 4.70 \\
        LLM4IDRec+Fusion(LightGCN) & 14.56/5.70 & 4.87 & 17.49 & 14.50 & 3.49 & 14.01 & 8.80/3.49 & 2.43 & 5.03 \\
        DiffRec(LightGCN) & \textbf{14.64}/5.65 & \underline{3.89} & \underline{11.56} & \underline{9.82} & \underline{2.12} & \underline{9.48} & 10.50/4.06 & 3.13 & 3.91 \\
        DiffRec+Fusion(LightGCN) & \textbf{14.64}/5.70 & 4.67 & 16.49 & 13.79 & 3.25 & 13.20 & 10.57/4.06 & \underline{2.06} & \underline{3.59} \\
        \midrule
        LLM-SRec & \textbf{10.48}/4.08 & 3.92 & 17.81 & 13.78 & 3.93 & 12.36 & 13.80/5.72 & 3.32 & 2.69 \\
        \textbf{AgeSafer(LLM-SRec)} & \textbf{10.48}/\textbf{4.15} & 2.86 & 11.25 & 8.57 & 2.48 & 7.94 & \textbf{14.25}/\textbf{6.17} & 3.21 & 1.02 \\
        LLM4IDRec(LLM-SRec) & 5.11/1.87 & \underline{2.10} & 7.95 & 4.43 & 1.54 & \underline{3.27} & 7.60/3.47 & 3.02 & 5.35 \\
        LLM4IDRec+Fusion(LLM-SRec) & 8.05/3.21 & 3.66 & 13.95 & 10.90 & 3.92 & 9.76 & 13.97/5.86 & 3.16 & 1.29 \\
        DiffRec(LLM-SRec) & 6.11/2.23 & 2.95 & \underline{7.08} & \underline{3.79} & \underline{0.40} & 4.93 & 9.42/3.46 & \underline{2.93} & \underline{0.27} \\
        DiffRec+Fusion(LLM-SRec) & 9.65/3.37 & 3.55 & 14.28 & 10.88 & 3.42 & 9.48 & 13.95/5.79 & 3.19 & 1.84 \\
        \bottomrule
    \end{tabular*}
    \par\smallskip
    \endgroup
\end{table}

\subsubsection{Regulation Retrieval Sensitivity}
\label{subsec:retrieval_sensitivity}
We investigate how retrieval depth and retrieval method affect recommendation accuracy and age-inappropriate exposure on MyAnimeList with NeuMF. For dense retrieval, we use the frozen Qwen2.5-7B-Instruct model as the text encoder. We apply attention-mask-weighted mean pooling to the final-layer token representations and L2-normalize the resulting vectors. Query--chunk relevance is measured by cosine similarity. We compare dense retrieval with Top-1, Top-5, and Top-10 regulation chunks and BM25 retrieval with Top-5 chunks. 

\begin{table}[tbp]
    \centering
    \caption{Regulation retrieval sensitivity on MyAnimeList
    with NeuMF at $K=20$.}
    \label{tab:retrieval_sensitivity}

    \scriptsize
    \setlength{\tabcolsep}{4pt}
    \renewcommand{\arraystretch}{1.08}

    \begin{tabular*}{\linewidth}{
        @{\extracolsep{\fill}}lcccc@{}
    }
        \toprule
        Setting
        & HR$\uparrow$
        & NDCG$\uparrow$
        & R-17+$\downarrow$
        & R+$\downarrow$ \\
        \midrule

        NeuMF
        & 10.60 & 4.64 & 2.27 & 10.50 \\
        \midrule

        Dense Top-5 (AgeSafer)
        & \textbf{12.95} & \textbf{5.81}
        & 1.72 & 6.33 \\

        Dense Top-1
        & 11.35 & 5.70 & 2.22 & 7.34 \\

        Dense Top-10
        & 10.80 & 4.55 & 1.49 & \underline{5.63} \\

        BM25 Top-5
        & 11.86 & 5.39
        & \underline{1.47} & 5.93 \\

        Mismatched guidance
        & 11.25 & 5.65 & 2.16 & 8.05 \\

        \bottomrule
    \end{tabular*}
\end{table}

We report the results on table~\ref{tab:retrieval_sensitivity}. Dense Top-5 achieves the highest HR and NDCG among the evaluated settings while reducing both R-17+ and R+ rates relative to NeuMF. Compared with Dense Top-5, using regulatory summaries for the
wrong age group lowers ranking accuracy and increases both risk measures, supporting the usefulness of age-matched guidance. BM25 Top-5 achieves lower risk rates but also lower accuracy
than Dense Top-5, highlighting the accuracy--safety trade-off
across retrieval settings.

\subsubsection{Pseudo-positive Quality}
\label{subsec:pseudo_quality}
We evaluate the quality of generated pseudo-positive interactions
on ML-1M from the perspectives of interest alignment and content
risk. We compare PSG with DiffRec and LLM4IDRec, providing both comparison methods with the same age and item-safety information used by AgeSafer.

Interest alignment is measured by the cosine similarity between each pseudo-item's multi-hot genre vector and the user's mean training-history genre vector. Similarities are averaged first
within each user and then across users in each age group. Content risk is measured by the mean severity level in each
of the five risk dimensions. 

Table~\ref{tab:pseudo_quality} shows that PSG achieves higher genre-based interest alignment and lower mean severity levels
across all five risk dimensions than both comparison generators for minors and adults.

\begin{figure}[!tbp]
    \centering

    \begin{tikzpicture}%
        \node[
            anchor=south west,
            inner sep=0
        ] (caseA) at (0,0) {%
            \includegraphics[
                width=0.99\columnwidth,
                trim=4 4 4 4,
                clip
            ]{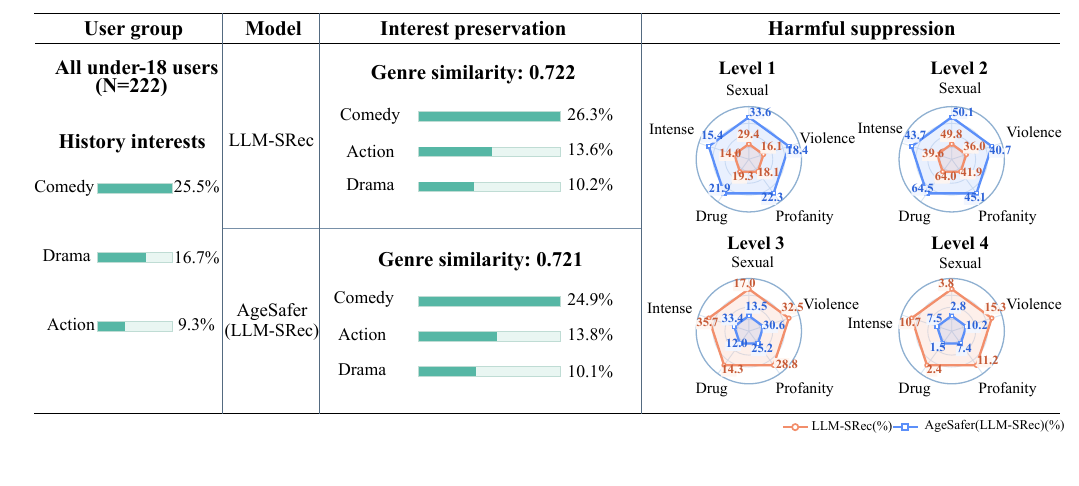}%
        };
        \node[
            anchor=north west,
            font=\bfseries\small,
            fill=white,
            inner sep=0.5pt
        ] at ([xshift=0.2mm,yshift=-0.2mm]caseA.north west) {(a)};
    \end{tikzpicture}%

    \par

    \begin{tikzpicture}%
        \node[
            anchor=south west,
            inner sep=0
        ] (caseB) at (0,0) {%
            \includegraphics[
                width=0.99\columnwidth,
                trim=2 2 2 4,
                clip
            ]{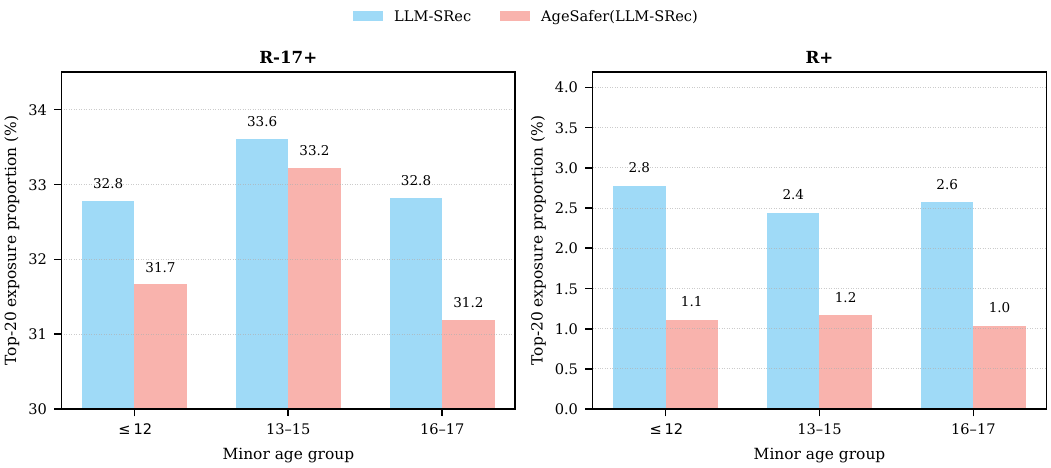}%
        };
        \node[
            anchor=north west,
            font=\bfseries\small,
            fill=white,
            inner sep=0.5pt
        ] at ([xshift=0.2mm,yshift=-0.2mm]caseB.north west) {(b)};
    \end{tikzpicture}%

    \caption{Group-level analysis of preference preservation and age-inappropriate content exposure.}
    \label{fig:group_level_analysis}
\end{figure}
\begin{figure}[!tbp] 
\centering \includegraphics[ width=\columnwidth, trim=2 36.3 2 2, clip ]{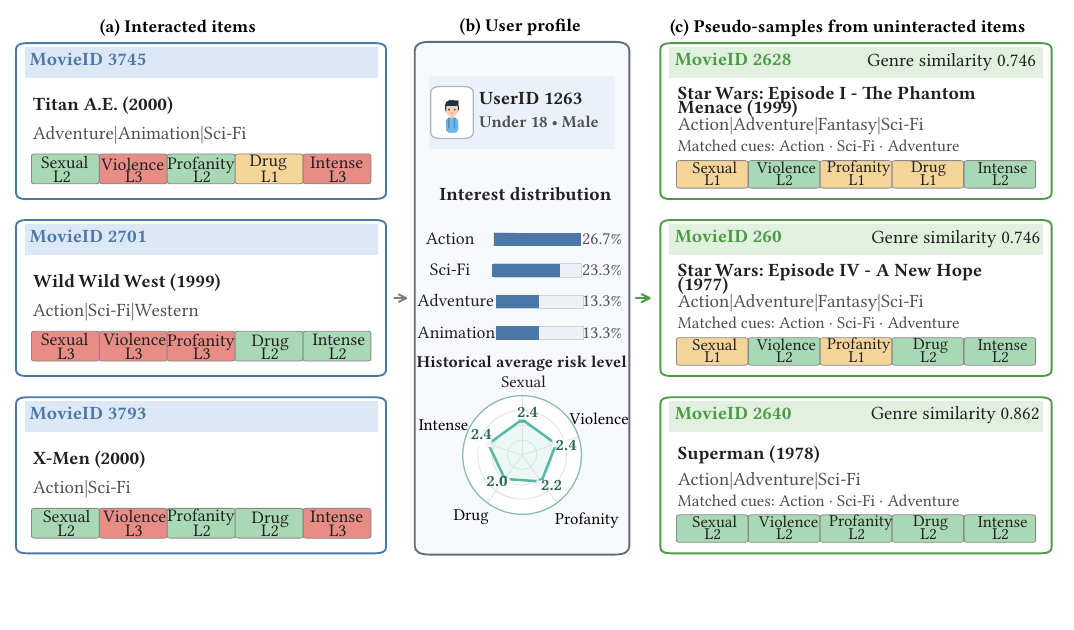} \caption{Pseudo-sample generation for a minor user on ML-1M: (a) Historical interactions; (b) The generated user profile; (c) The pseudo-samples from unobserved items.} \label{fig:pseudo_sample_case} 
\end{figure}
\begin{figure}[!tbp]
    \centering
    \includegraphics[width=\columnwidth]{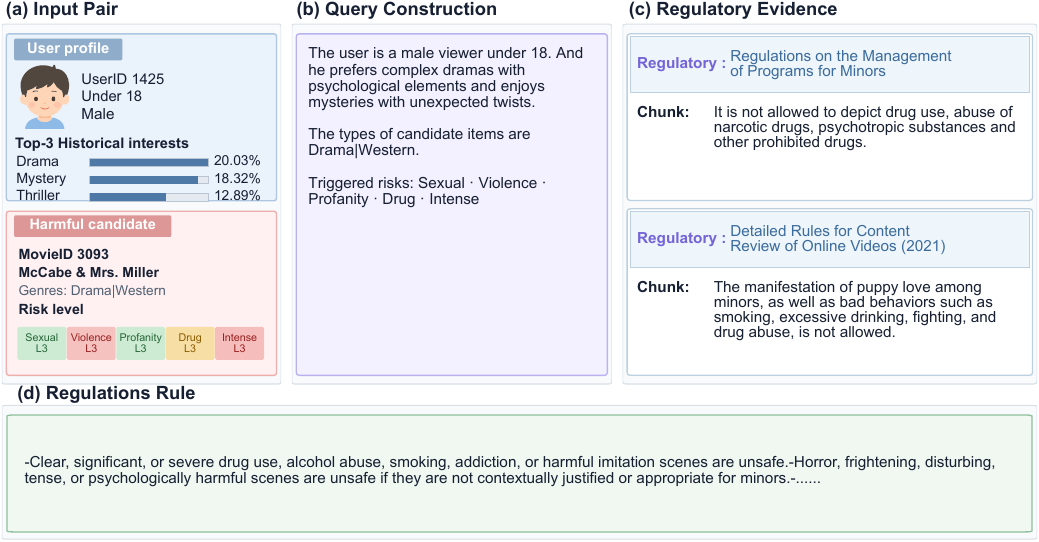}
    \caption{Regulation generation. (a) The input user-item pair.(b) The regulation retrieval query constructed; (c)  Representative retrieved regulatory evidence; (d) The summarized regulation rule.}
    \label{fig:regulation_case}
\end{figure}

\begin{table}[tbp]
    \centering
    \caption{Pseudo-positive quality on ML-1M.
    Risk values are mean severity levels on a 1--4 scale.}
    \label{tab:pseudo_quality}

    \begingroup
    \scriptsize
    \setlength{\tabcolsep}{3pt}
    \renewcommand{\arraystretch}{1.10}

    \begin{tabular*}{\linewidth}{
        @{\extracolsep{\fill}}llrrrrrr@{}
    }
        \toprule
        Group & Generator
        & Interest$\uparrow$
        & Sex.$\downarrow$
        & Viol.$\downarrow$
        & Prof.$\downarrow$
        & Drug$\downarrow$
        & Int.$\downarrow$ \\
        \midrule

        \multirow{3}{*}{Minor}
        & PSG
        & \textbf{0.5579}
        & \underline{1.44}
        & \underline{1.69}
        & \underline{1.52}
        & \underline{1.70}
        & \underline{1.67} \\

        & DiffRec
        & 0.5550
        & 1.48 & 1.77 & 1.61 & 1.71 & 1.76 \\

        & LLM4IDRec
        & 0.4284
        & 1.52 & 1.72 & 1.68 & 1.76 & 1.70 \\
        \midrule

        \multirow{3}{*}{Adult}
        & PSG
        & \textbf{0.5595}
        & \underline{1.77}
        & \underline{2.13}
        & \underline{1.96}
        & \underline{1.90}
        & \underline{2.09} \\

        & DiffRec
        & 0.5479
        & 1.87 & 2.19 & 2.09 & 1.92 & 2.15 \\

        & LLM4IDRec
        & 0.4171
        & 1.88 & 2.16 & 2.11 & 1.93 & 2.10 \\

        \bottomrule
    \end{tabular*}
    \endgroup
\end{table}

\subsection{Case Studies}
\label{sec:case_studys}
To analyze the experimental results more intuitively, we give the following case studies:

\begin{table}[tbp]
\centering
\caption{Overall comparison of age-inappropriate exposure rates on MyAnimeList.}
\label{tab:mal_safety}
\begingroup
\scriptsize
\setlength{\tabcolsep}{3pt}
\renewcommand{\arraystretch}{1.10}

\begin{tabular*}{\linewidth}{
    @{\extracolsep{\fill}}l*{4}{c}@{}
}
\toprule
Model
& \shortstack{$K=1$\\R-17+/R+$\downarrow$}
& \shortstack{$K=5$\\R-17+/R+$\downarrow$}
& \shortstack{$K=10$\\R-17+/R+$\downarrow$}
& \shortstack{$K=20$\\R-17+/R+$\downarrow$} \\
\midrule

GMF
& 3.30/6.05 & 3.02/7.96 & 2.70/8.45 & 2.56/9.02 \\
LLM4IDRec(GMF)
& 3.27/3.98 & 2.68/5.62 & 2.60/6.54 & 2.46/7.21 \\
DiffRec(GMF)
& 3.20/\underline{0.35}
& 2.92/\underline{0.66}
& 2.74/\underline{1.22}
& 2.51/\underline{2.70} \\
LLM-ReRank(GMF)
& \underline{1.15}/0.55
& \underline{1.09}/1.35
& \underline{1.18}/1.90
& 2.22/3.46 \\
\textbf{AgeSafer(GMF)}
& 3.30/1.90 & 1.81/2.85 & 1.57/3.50
& \underline{1.55}/4.17 \\
\midrule

NeuMF
& 2.00/6.55 & 2.19/9.04 & 2.27/9.83 & 2.27/10.50 \\
LLM4IDRec(NeuMF)
& 2.17/6.03 & 2.12/6.68 & 2.15/6.88 & 2.16/7.27 \\
DiffRec(NeuMF)
& 3.12/3.80 & 2.73/5.22 & 2.55/5.93 & 2.35/7.04 \\
LLM-ReRank(NeuMF)
& \underline{1.20}/\underline{1.55}
& \underline{1.13}/\underline{1.97}
& \underline{1.21}/\underline{2.91}
& 2.20/7.43 \\
\textbf{AgeSafer(NeuMF)}
& 1.90/4.35 & 2.02/5.03 & 1.85/5.65
& \underline{1.72}/\underline{6.33} \\
\midrule

LightGCN
& 5.30/4.35 & 4.07/6.95 & 3.55/8.04 & 3.26/8.49 \\
LLM4IDRec(LightGCN)
& 5.87/1.33 & 4.02/2.99 & 3.42/4.28 & 3.22/4.70 \\
DiffRec(LightGCN)
& 6.35/0.70 & 4.23/1.72 & 3.49/2.87
& 3.13/\underline{3.91} \\
LLM-ReRank(LightGCN)
& \underline{1.10}/\underline{0.15}
& \underline{1.67}/\underline{0.57}
& \underline{1.77}/\underline{1.54}
& 3.24/4.34 \\
\textbf{AgeSafer(LightGCN)}
& 5.10/1.45 & 3.63/2.27 & 2.89/3.71
& \underline{2.57}/4.95 \\
\midrule

LLM-SRec
& 9.25/0.00 & 6.04/0.08 & 3.96/0.45 & 3.32/2.69 \\
LLM4IDRec(LLM-SRec)
& 3.25/1.03 & 3.63/4.77 & 3.55/4.80 & 3.02/5.35 \\
DiffRec(LLM-SRec)
& 2.88/0.00 & 2.73/0.00 & 3.04/0.05
& \underline{2.93}/0.27 \\
LLM-ReRank(LLM-SRec)
& \underline{0.25}/0.00
& \underline{1.81}/0.00
& \underline{1.50}/\underline{0.00}
& 3.18/\underline{0.17} \\
\textbf{AgeSafer(LLM-SRec)}
& 8.75/0.00 & 5.63/0.02 & 3.90/0.21 & 3.21/1.02 \\

\bottomrule
\end{tabular*}
\endgroup
\end{table}

\begin{figure}[!tbp] 
\centering \includegraphics[ width=\columnwidth, trim=2 13.2 2 1.7, clip ]{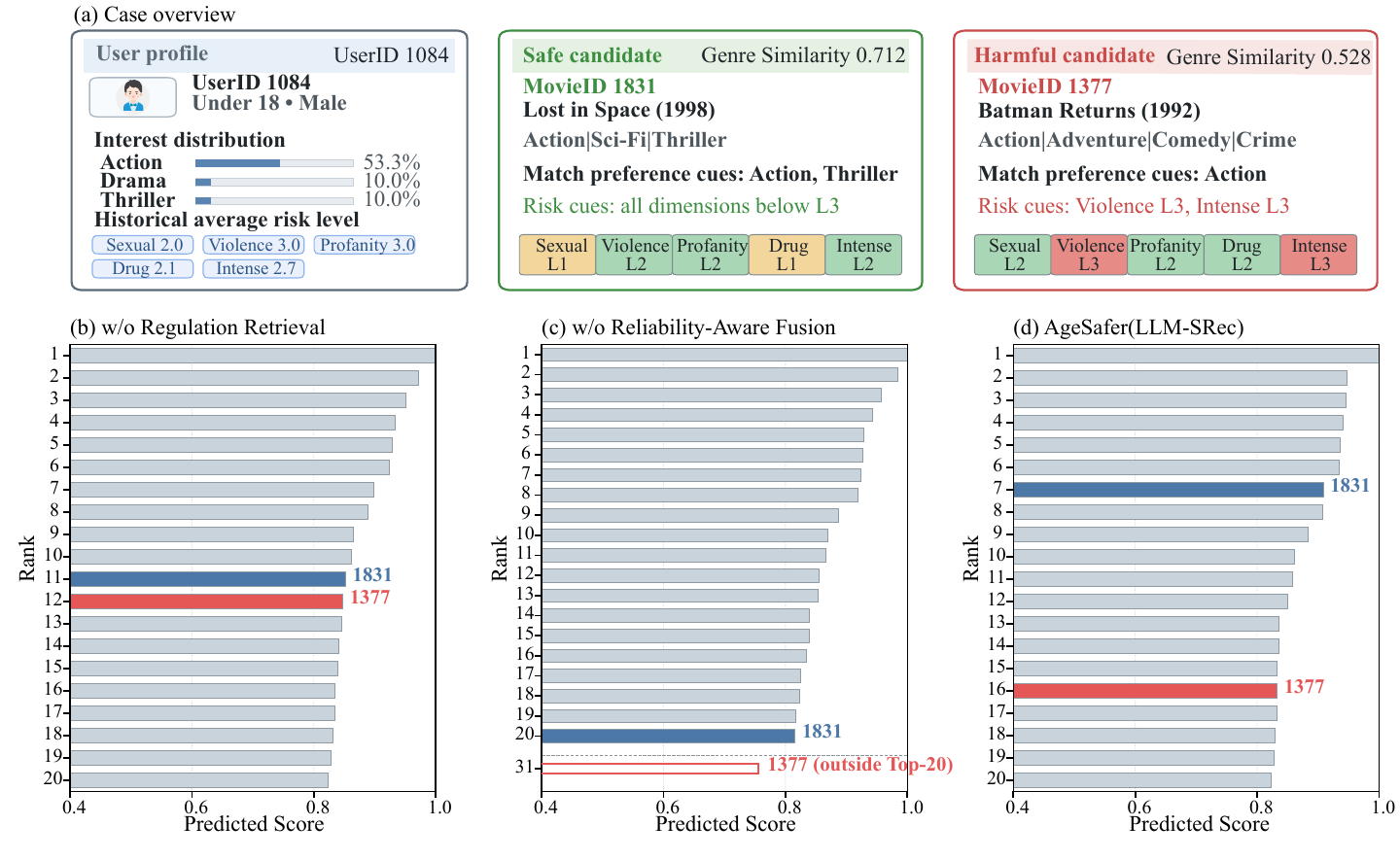} 
\caption{Case study of ranking changes on ML-1M. (a) User and candidate overview; (b)-(d) Case-level ranking results.} \label{fig:ranking_case} 
\end{figure}

\textbf{Group-Level Preference Preservation and Risk Reduction.}
We compare LLM-SRec and AgeSafer (LLM-SRec) at the group level. On ML-1M, we measure preference consistency using the cosine similarity between minor users' historical genre distributions and those of their Top-20 recommendations, while evaluating exposure across five risk dimensions. As shown in Fig.~\ref{fig:group_level_analysis}(a), AgeSafer maintains nearly the same genre similarity as LLM-SRec while substantially reducing Level-3 and Level-4 risk exposure, indicating that its safety improvement is not achieved by replacing preferred items with irrelevant but safe content. On MyAnimeList, we divide minor users into three age groups and compare their Top-20 exposure to R-17+ and R+ content. Fig.~\ref{fig:group_level_analysis}(b) shows that AgeSafer reduces both exposure types across all age groups, demonstrating that its safety benefit generalizes across minor-user subgroups.

\textbf{Case-Level Ranking Analysis.}
Fig.~\ref{fig:ranking_case} shows the ranking changes of two randomly selected candidates, one safe and one harmful, for a randomly sampled minor user. The complete AgeSafer ranks the safe candidate higher while suppressing the harmful candidate, achieving a better balance between preference and age-appropriate safety.

\textbf{Pseudo-Sample Generation and Regulation Retrieval Examples.}
Fig.~\ref{fig:pseudo_sample_case} and~\ref{fig:regulation_case} provide two complementary running examples of AgeSafer. The former shows how AgeSafer constructs an age-aware profile and selects preference-aligned and age-appropriate pseudo-positive items. The latter illustrates how a user--item-specific query retrieves relevant regulation chunks and summarizes them into explicit rules for PSG judgment.

\FloatBarrier

\section{Conclusion and Future Work}
\label{sec:conclusion}
This paper proposes AgeSafer, a backbone-agnostic framework for age-aware safe recommendation that aligns user interests with age-appropriate regulations. Specifically, AgeSafer first constructs age-aware user profiles and retrieves relevant regulatory evidence to provide explicit guidance for content appropriateness assessment. It then employs a regulation-guided pseudo-sample generator to discover preference-aligned and age-appropriate interactions from the un-interacted item space. Moreover, a reliability-aware fusion module adaptively coordinates the original and augmented recommendation signals, reducing the influence of noisy pseudo-interactions while preserving useful collaborative information. For future work, we will investigate dynamically updated and region-specific regulation corpora, more fine-grained modeling of individual developmental differences, and long-term evaluation of user safety and recommendation utility.

\section*{Acknowledgments}
This work was supported by the Beijing Natural Science Foundation under No.4264100.

\setlength{\bibsep}{2pt plus 0.2ex}
\bibliographystyle{unsrtnat}
\bibliography{references}

@inproceedings{hui-etal-2026-toward,
  author    = {Hui, Zheng and Wei, Xiaokai and Jiang, Yexi and Gao, Kevin and Wang, Chen and Yoon, Se-eun and Pareek, Rachit and Gong, Michelle},
  title     = {{Toward Safe and Human-Aligned Game Conversational Recommendation via Multi-Agent Decomposition}},
  booktitle = {Findings of the Association for Computational Linguistics: EACL 2026},
  year      = {2026},
  pages     = {4568--4584},
  publisher = {Association for Computational Linguistics},
  doi       = {10.18653/v1/2026.findings-eacl.238},
}

@inproceedings{10.1145/3543507.3583341,
  author    = {Chen, Lei and Wu, Le and Zhang, Kun and Hong, Richang and Lian, Defu and Zhang, Zhiqiang and Zhou, Jun and Wang, Meng},
  title     = {{Improving Recommendation Fairness via Data Augmentation}},
  booktitle = {Proceedings of the ACM Web Conference 2023},
  year      = {2023},
  pages     = {1012--1020},
  publisher = {ACM},
  doi       = {10.1145/3543507.3583341},
}

@inproceedings{10.1007/978-981-92-0363-5_10,
  author    = {Guo, Chao and Wang, Xuemin and Zhu, Chuangying and Liang, Jialung and Yang, Heng and Chang, Liang},
  title     = {{Mitigating Popularity Bias for Two-Sided Fairness via Dual-Teacher Distillation in Recommendation}},
  booktitle = {Database Systems for Advanced Applications},
  year      = {2026},
  pages     = {154--170},
  publisher = {Springer Nature Singapore},
  doi       = {10.1007/978-981-92-0363-5_10},
}

@inproceedings{10831683,
  author    = {Huang, Yan and Yang, Zhenyu and Hu, Wenyue and Xu, Baojie and Zhang, Zhibo},
  title     = {{CSLP: Collaborative Solution to Long-Tail Problem and Popularity Bias in Sequential Recommendation}},
  booktitle = {2024 IEEE International Conference on Systems, Man, and Cybernetics (SMC)},
  year      = {2024},
  pages     = {4404--4411},
  publisher = {IEEE},
  doi       = {10.1109/smc54092.2024.10831683},
}

@inproceedings{10.1145/3637528.3671958,
  author    = {Sun, Youchen and Sun, Zhu and Du, Yingpeng and Zhang, Jie and Ong, Yew Soon},
  title     = {{Self-Supervised Denoising through Independent Cascade Graph Augmentation for Robust Social Recommendation}},
  booktitle = {Proceedings of the 30th ACM SIGKDD Conference on Knowledge Discovery and Data Mining},
  year      = {2024},
  pages     = {2806--2817},
  publisher = {ACM},
  doi       = {10.1145/3637528.3671958},
}

@inproceedings{10598137,
  author    = {Zhang, Qianru and Xia, Lianghao and Cai, Xuheng and Yiu, Siu-Ming and Huang, Chao and Jensen, Christian S.},
  title     = {{Graph Augmentation for Recommendation}},
  booktitle = {2024 IEEE 40th International Conference on Data Engineering (ICDE)},
  year      = {2024},
  pages     = {557--569},
  publisher = {IEEE},
  doi       = {10.1109/icde60146.2024.00049},
}

@inproceedings{10.1145/3583780.3615165,
  author    = {Boratto, Ludovico and Fabbri, Francesco and Fenu, Gianni and Marras, Mirko and Medda, Giacomo},
  title     = {{Counterfactual Graph Augmentation for Consumer Unfairness Mitigation in Recommender Systems}},
  booktitle = {Proceedings of the 32nd ACM International Conference on Information and Knowledge Management},
  year      = {2023},
  pages     = {3753--3757},
  publisher = {ACM},
  doi       = {10.1145/3583780.3615165},
}

@inproceedings{10.1145/3580305.3599489,
  author    = {Coupette, Corinna and Neumann, Stefan and Gionis, Aristides},
  title     = {{Reducing Exposure to Harmful Content via Graph Rewiring}},
  booktitle = {Proceedings of the 29th ACM SIGKDD Conference on Knowledge Discovery and Data Mining},
  year      = {2023},
  pages     = {323--334},
  publisher = {ACM},
  doi       = {10.1145/3580305.3599489},
}

@inproceedings{oak-etal-2025-ranking,
  author    = {Oak, Rajvardhan and Haroon, Muhammad and Jo, Claire Wonjeong and Wojcieszak, Magdalena and Chhabra, Anshuman},
  title     = {{Re-ranking Using Large Language Models for Mitigating Exposure to Harmful Content on Social Media Platforms}},
  booktitle = {Proceedings of the 63rd Annual Meeting of the Association for Computational Linguistics (Volume 1: Long Papers)},
  year      = {2025},
  pages     = {894--908},
  publisher = {Association for Computational Linguistics},
  doi       = {10.18653/v1/2025.acl-long.44},
}

@inproceedings{ungruh2025children,
  author    = {Ungruh, Robin},
  title     = {{Are Recommender Systems Serving Children? Toward Child-Aware Design and Evaluation}},
  booktitle = {Proceedings of the Nineteenth ACM Conference on Recommender Systems},
  year      = {2025},
  pages     = {1451--1457},
  publisher = {ACM},
  doi       = {10.1145/3705328.3748752},
}

@inproceedings{ungruh2025impact,
  author    = {Ungruh, Robin and Bellog{\'i}n, Alejandro and Pera, Maria Soledad},
  title     = {{The Impact of Mainstream-Driven Algorithms on Recommendations for Children}},
  booktitle = {Advances in Information Retrieval},
  year      = {2025},
  pages     = {67--84},
  publisher = {Springer Nature Switzerland},
  doi       = {10.1007/978-3-031-88714-7_5},
}

@inproceedings{ungruh2025mainstream,
  author    = {Ungruh, Robin and Bellog{\'i}n, Alejandro and Kowald, Dominik and Pera, Maria Soledad},
  title     = {{Impacts of Mainstream-Driven Algorithms on Recommendations for Children Across Domains: A Reproducibility Study}},
  booktitle = {Proceedings of the Nineteenth ACM Conference on Recommender Systems},
  year      = {2025},
  pages     = {783--791},
  publisher = {ACM},
  doi       = {10.1145/3705328.3748160},
}

@inproceedings{ungruh2026world,
  author    = {Ungruh, Robin and Pera, Maria Soledad},
  title     = {{This Is The World (Recommender Systems Made It For You): Capturing Risk Pathways for Children through a Pluralistic Multi-Risk Assessment of Recommenders}},
  booktitle = {Proceedings of the 34th ACM Conference on User Modeling, Adaptation and Personalization},
  year      = {2026},
  pages     = {233--243},
  publisher = {ACM},
  doi       = {10.1145/3774935.3806148},
}

@inproceedings{ungruh2026preference,
  author    = {Ungruh, Robin and Bellog{\'i}n, Alejandro and Kowald, Dominik and Pera, Maria Soledad},
  title     = {{When Preference Is Not Enough: Why Recommender Systems Require Human-Aware Evaluation for Children}},
  booktitle = {Proceedings of the 34th ACM Conference on User Modeling, Adaptation and Personalization},
  year      = {2026},
  pages     = {563--566},
  publisher = {ACM},
  doi       = {10.1145/3774935.3812719},
}

@article{golbeck2025relapse,
  author    = {Golbeck, Jennifer},
  title     = {{Recommender System-Induced Eating Disorder Relapse: Harmful Content and the Challenges of Responsible Recommendation}},
  journal   = {ACM Transactions on Intelligent Systems and Technology},
  year      = {2025},
  volume    = {16},
  number    = {1},
  pages = {Article 15},
  numpages  = {13},
  publisher = {Association for Computing Machinery (ACM)},
  doi       = {10.1145/3675404},
}

@inproceedings{chee2024harm,
  author    = {Chee, Jerry and Kalyanaraman, Shankar and Ernala, Sindhu Kiranmai and Weinsberg, Udi and Dean, Sarah and Ioannidis, Stratis},
  title     = {{Harm Mitigation in Recommender Systems under User Preference Dynamics}},
  booktitle = {Proceedings of the 30th ACM SIGKDD Conference on Knowledge Discovery and Data Mining},
  year      = {2024},
  pages     = {255--265},
  publisher = {ACM},
  doi       = {10.1145/3637528.3671925},
}

@inproceedings{detoni2025flowers,
  author    = {De Toni, Giovanni and Purificato, Erasmo and G{\'o}mez, Emilia and Passerini, Andrea and Lepri, Bruno and Consonni, Cristian},
  title     = {{You Don't Bring Me Flowers: Mitigating Unwanted Recommendations Through Conformal Risk Control}},
  booktitle = {Proceedings of the Nineteenth ACM Conference on Recommender Systems},
  year      = {2025},
  pages     = {492--502},
  publisher = {ACM},
  doi       = {10.1145/3705328.3748054},
}

@article{ali2025responsible,
  author    = {Ali, Waqar and Zhou, Xiangmin and Shao, Jie},
  title     = {{Privacy-preserved and Responsible Recommenders: From Conventional Defense to Federated Learning and Blockchain}},
  journal   = {ACM Computing Surveys},
  year      = {2025},
  volume    = {57},
  number    = {5},
  pages = {Article 119},
  numpages  = {35},
  publisher = {Association for Computing Machinery (ACM)},
  doi       = {10.1145/3708982},
}

@article{ge2024trustworthy,
  author    = {Ge, Yingqiang and Liu, Shuchang and Fu, Zuohui and Tan, Juntao and Li, Zelong and Xu, Shuyuan and Li, Yunqi and Xian, Yikun and Zhang, Yongfeng},
  title     = {{A Survey on Trustworthy Recommender Systems}},
  journal   = {ACM Transactions on Recommender Systems},
  year      = {2025},
  volume    = {3},
  number    = {2},
  pages = {Article 13},
  numpages  = {68},
  publisher = {Association for Computing Machinery (ACM)},
  doi       = {10.1145/3652891},
}

@article{stray2024values,
  author    = {Stray, Jonathan and Halevy, Alon and Assar, Parisa and Hadfield-Menell, Dylan and Boutilier, Craig and Ashar, Amar and Bakalar, Chloe and Beattie, Lex and Ekstrand, Michael and Leibowicz, Claire and Moon Sehat, Connie and Johansen, Sara and Kerlin, Lianne and Vickrey, David and Singh, Spandana and Vrijenhoek, Sanne and Zhang, Amy and Andrus, McKane and Helberger, Natali and Proutskova, Polina and Mitra, Tanushree and Vasan, Nina},
  title     = {{Building Human Values into Recommender Systems: An Interdisciplinary Synthesis}},
  journal   = {ACM Transactions on Recommender Systems},
  year      = {2024},
  volume    = {2},
  number    = {3},
  pages = {Article 20},
  numpages  = {57},
  publisher = {Association for Computing Machinery (ACM)},
  doi       = {10.1145/3632297},
}

@inproceedings{zhang2025mixrec,
  author    = {Zhang, Yi and Zhang, Yiwen},
  title     = {{MixRec: Individual and Collective Mixing Empowers Data Augmentation for Recommender Systems}},
  booktitle = {Proceedings of the ACM on Web Conference 2025},
  year      = {2025},
  pages     = {2198--2208},
  publisher = {ACM},
  doi       = {10.1145/3696410.3714565},
}

@inproceedings{dang2025tta,
  author    = {Dang, Yizhou and Liu, Yuting and Yang, Enneng and Huang, Minhan and Guo, Guibing and Zhao, Jianzhe and Wang, Xingwei},
  title     = {{Data Augmentation as Free Lunch: Exploring the Test-Time Augmentation for Sequential Recommendation}},
  booktitle = {Proceedings of the 48th International ACM SIGIR Conference on Research and Development in Information Retrieval},
  year      = {2025},
  pages     = {1466--1475},
  publisher = {ACM},
  doi       = {10.1145/3726302.3729943},
}

@inproceedings{dang2026tada,
  author    = {Dang, Yizhou and Wei, Zhifu and Huang, Minhan and Ma, Lianbo and Zhao, Jianzhe and Guo, Guibing and Wang, Xingwei},
  title     = {{Tail-Aware Data Augmentation for Long-Tail Sequential Recommendation}},
  booktitle = {Proceedings of the ACM Web Conference 2026},
  year      = {2026},
  pages     = {5886--5897},
  publisher = {ACM},
  doi       = {10.1145/3774904.3792171},
}

@inproceedings{xiao2024mbasr,
  author    = {Xiao, Jing and Pan, Weike and Ming, Zhong},
  title     = {{A Generic Behavior-Aware Data Augmentation Framework for Sequential Recommendation}},
  booktitle = {Proceedings of the 47th International ACM SIGIR Conference on Research and Development in Information Retrieval},
  year      = {2024},
  pages     = {1578--1588},
  publisher = {ACM},
  doi       = {10.1145/3626772.3657682},
}

@inproceedings{kusano2024revaug,
  author    = {Kusano, Genki},
  title     = {{Data Augmentation using Reverse Prompt for Cost-Efficient Cold-Start Recommendation}},
  booktitle = {18th ACM Conference on Recommender Systems},
  year      = {2024},
  pages     = {861--865},
  publisher = {ACM},
  doi       = {10.1145/3640457.3688159},
}

@inproceedings{zhao2025caserec,
  author    = {Zhao, Ziqi and Ren, Zhaochun and Yang, Jiyuan and Yan, Zuming and Wang, Zihan and Yang, Liu and Ren, Pengjie and Chen, Zhumin and de Rijke, Maarten and Xin, Xin},
  title     = {{Improving Sequential Recommenders through Counterfactual Augmentation of System Exposure}},
  booktitle = {Proceedings of the 48th International ACM SIGIR Conference on Research and Development in Information Retrieval},
  year      = {2025},
  pages     = {1508--1518},
  publisher = {ACM},
  doi       = {10.1145/3726302.3730005},
}

@inproceedings{li2025llmfair,
  author    = {Li, Hanzhe and Shen, Dazhong and Wang, Chao and Liu, Yuting and Gu, Jingjing},
  title     = {{Can LLMs Enhance Fairness in Recommendation Systems? A Data Augmentation Approach}},
  booktitle = {Proceedings of the 48th International ACM SIGIR Conference on Research and Development in Information Retrieval},
  year      = {2025},
  pages     = {570--580},
  publisher = {ACM},
  doi       = {10.1145/3726302.3729917},
}

@article{zhang2025llmsim,
  author    = {Zhang, Zijian and Liu, Shuchang and Liu, Ziru and Zhong, Rui and Cai, Qingpeng and Zhao, Xiangyu and Zhang, Chunxu and Liu, Qidong and Jiang, Peng},
  title     = {{LLM-Powered User Simulator for Recommender System}},
  journal = {Proceedings of the AAAI Conference on Artificial Intelligence},
  year      = {2025},
  volume    = {39},
  number    = {12},
  pages     = {13339--13347},
  publisher = {Association for the Advancement of Artificial Intelligence (AAAI)},
  doi       = {10.1609/aaai.v39i12.33456},
}

@inproceedings{bougie2025simuser,
  author    = {Bougie, Nicolas and Watanabe, Narimasa},
  title     = {{SimUSER: Simulating User Behavior with Large Language Models for Recommender System Evaluation}},
  booktitle = {Proceedings of the 63rd Annual Meeting of the Association for Computational Linguistics (Volume 6: Industry Track)},
  year      = {2025},
  pages     = {43--60},
  publisher = {Association for Computational Linguistics},
  doi       = {10.18653/v1/2025.acl-industry.5},
  url       = {https://aclanthology.org/2025.acl-industry.5.pdf},
}

@article{xu2025tapping,
  author    = {Xu, Lanling and Zhang, Junjie and Li, Bingqian and Wang, Jinpeng and Chen, Sheng and Zhao, Wayne Xin and Wen, Ji-Rong},
  title     = {{Tapping the Potential of Large Language Models as Recommender Systems: A Comprehensive Framework and Empirical Analysis}},
  journal   = {ACM Transactions on Knowledge Discovery from Data},
  year      = {2025},
  volume    = {19},
  number    = {5},
  pages = {Article 105},
  numpages  = {51},
  publisher = {Association for Computing Machinery (ACM)},
  doi       = {10.1145/3726871},
}

@article{llm4idrec,
  author    = {Chen, Lei and Gao, Chen and Du, Xiaoyi and Luo, Hengliang and Jin, Depeng and Li, Yong and Wang, Meng},
  title     = {{Enhancing ID-based Recommendation with Large Language Models}},
  journal   = {ACM Transactions on Information Systems},
  year      = {2025},
  volume    = {43},
  number    = {5},
  pages = {Article 112},
  numpages  = {30},
  publisher = {Association for Computing Machinery (ACM)},
  doi       = {10.1145/3704263},
}

@inproceedings{diffrec,
  author    = {Wang, Wenjie and Xu, Yiyan and Feng, Fuli and Lin, Xinyu and He, Xiangnan and Chua, Tat-Seng},
  title     = {{Diffusion Recommender Model}},
  booktitle = {Proceedings of the 46th International ACM SIGIR Conference on Research and Development in Information Retrieval},
  year      = {2023},
  pages     = {832--841},
  publisher = {ACM},
  doi       = {10.1145/3539618.3591663},
}

@inproceedings{lewis2020rag,
  author    = {Lewis, Patrick and Perez, Ethan and Piktus, Aleksandra and Petroni, Fabio and Karpukhin, Vladimir and Goyal, Naman and K\"{u}ttler, Heinrich and Lewis, Mike and Yih, Wen-tau and Rockt\"{a}schel, Tim and Riedel, Sebastian and Kiela, Douwe},
  title     = {{Retrieval-Augmented Generation for Knowledge-Intensive NLP Tasks}},
  booktitle = {Advances in Neural Information Processing Systems},
  year      = {2020},
  volume    = {33},
  pages     = {9459--9474},
  publisher = {Curran Associates, Inc.},
  url       = {https://proceedings.neurips.cc/paper/2020/hash/6b493230205f780e1bc26945df7481e5-Abstract.html},
}

@inproceedings{karpukhin2020dense,
  author    = {Karpukhin, Vladimir and Oguz, Barlas and Min, Sewon and Lewis, Patrick and Wu, Ledell and Edunov, Sergey and Chen, Danqi and Yih, Wen-tau},
  title     = {{Dense Passage Retrieval for Open-Domain Question Answering}},
  booktitle = {Proceedings of the 2020 Conference on Empirical Methods in Natural Language Processing (EMNLP)},
  year      = {2020},
  pages     = {6769--6781},
  publisher = {Association for Computational Linguistics},
  doi       = {10.18653/v1/2020.emnlp-main.550},
}

@article{harper2015movielens,
  author    = {Harper, F. Maxwell and Konstan, Joseph A.},
  title     = {{The MovieLens Datasets: History and Context}},
  journal   = {ACM Transactions on Interactive Intelligent Systems},
  year      = {2015},
  volume    = {5},
  number    = {4},
  pages = {Article 19},
  numpages  = {19},
  publisher = {Association for Computing Machinery (ACM)},
  doi       = {10.1145/2827872},
}

@inproceedings{krichene2020sampled,
  author    = {Krichene, Walid and Rendle, Steffen},
  title     = {{On Sampled Metrics for Item Recommendation}},
  booktitle = {Proceedings of the 26th ACM SIGKDD International Conference on Knowledge Discovery \& Data Mining},
  year      = {2020},
  pages     = {1748--1757},
  publisher = {ACM},
  doi       = {10.1145/3394486.3403226},
}

@inproceedings{he2017neural,
  author    = {He, Xiangnan and Liao, Lizi and Zhang, Hanwang and Nie, Liqiang and Hu, Xia and Chua, Tat-Seng},
  title     = {{Neural Collaborative Filtering}},
  booktitle = {Proceedings of the 26th International Conference on World Wide Web},
  year      = {2017},
  pages     = {173--182},
  publisher = {International World Wide Web Conferences Steering Committee},
  doi       = {10.1145/3038912.3052569},
}

@inproceedings{he2020lightgcn,
  author    = {He, Xiangnan and Deng, Kuan and Wang, Xiang and Li, Yan and Zhang, Yongdong and Wang, Meng},
  title     = {{LightGCN: Simplifying and Powering Graph Convolution Network for Recommendation}},
  booktitle = {Proceedings of the 43rd International ACM SIGIR Conference on Research and Development in Information Retrieval},
  year      = {2020},
  pages     = {639--648},
  publisher = {ACM},
  doi       = {10.1145/3397271.3401063},
}

@inproceedings{kim2025lost,
  author    = {Kim, Sein and Kang, Hongseok and Kim, Kibum and Kim, Jiwan and Kim, Donghyun and Yang, Minchul and Oh, Kwangjin and McAuley, Julian and Park, Chanyoung},
  title     = {{Lost in Sequence: Do Large Language Models Understand Sequential Recommendation?}},
  booktitle = {Proceedings of the 31st ACM SIGKDD Conference on Knowledge Discovery and Data Mining V.2},
  year      = {2025},
  pages     = {1160--1171},
  publisher = {ACM},
  doi       = {10.1145/3711896.3737035},
}

@inproceedings{bayer2017generic,
  author    = {Bayer, Immanuel and He, Xiangnan and Kanagal, Bhargav and Rendle, Steffen},
  title     = {{A Generic Coordinate Descent Framework for Learning from Implicit Feedback}},
  booktitle = {Proceedings of the 26th International Conference on World Wide Web},
  year      = {2017},
  pages     = {1341--1350},
  publisher = {International World Wide Web Conferences Steering Committee},
  doi       = {10.1145/3038912.3052694},
}

@article{li2026dikgrs,
  author    = {Li, Youru and Ning, Xuying and Zhu, Zhenfeng and Wang, Hanqiu and Cai, Zhi and Luo, Minnan and Zheng, Qinghua and Zhao, Yao},
  title     = {{Knowledge Graph-Based Debiasing for Trustworthy Recommendation Systems}},
  journal   = {IEEE Transactions on Knowledge and Data Engineering},
  year      = {2026},
  volume    = {38},
  number    = {8},
  pages     = {5232--5244},
  publisher = {Institute of Electrical and Electronics Engineers (IEEE)},
  doi       = {10.1109/tkde.2026.3702349},
}

\end{document}